\documentclass{article}
\usepackage[a4paper,left=3cm,right=3cm,top=3cm,bottom=3cm]{geometry}
\usepackage{authblk}

\usepackage[numbers,square]{natbib}
\usepackage{caption}

\usepackage[colorlinks=true,linkcolor=blue,citecolor=blue,urlcolor=blue]{hyperref}
\usepackage{url}
\usepackage{amsmath,amssymb,amsthm,mathtools}
\usepackage{booktabs}
\usepackage{float}
\newfloat{protocolbox}{tbp}{lob}
\floatname{protocolbox}{Box}
\usepackage{array}
\usepackage{tikz}
\usetikzlibrary{shapes.geometric, shapes.misc, arrows.meta}
\tikzset{
  m rep/.style={circle, fill=black, minimum size=2.6pt, inner sep=0pt},
  m na/.style ={rectangle, draw=red!85!black, fill=red!12, line width=0.5pt, minimum size=2.8pt, inner sep=0pt},
  m mc/.style ={circle, draw=violet!80, fill=violet!10, line width=0.6pt, minimum size=2.6pt, inner sep=0pt},
  m ho/.style ={diamond, fill=orange!85!black, minimum size=3.0pt, inner sep=0pt},
  m be/.style ={star, star points=5, star point ratio=2.2, fill=green!55!black, minimum size=3.4pt, inner sep=0pt},
  m bn/.style ={regular polygon, regular polygon sides=5, fill=blue!60!black, minimum size=3.2pt, inner sep=0pt},
  m as/.style ={circle, draw=black, fill=white, line width=0.5pt, minimum size=2.6pt, inner sep=0pt},
}
\usepackage{listings}
\def\R{\mathbb{R}}
\def\E{\mathbb{E}}
\def\Prob{\mathbb{P}}

\newcommand{\Var}{\mathrm{Var}}

\DeclareMathOperator*{\argmin}{arg\,min}

\title{Proof-carrying hypothesis testing: \\certified statistical inference by AI}

\author[*]{Patrick Rubin-Delanchy}
\author[*]{Andrew Jones}
\affil[*]{School of Mathematics, University of Edinburgh, U.K.}
\date{}
\begin{document}

\maketitle

\begin{abstract}
  Progress in formalisation technology, such as Lean, has allowed advanced mathematical proofs to be confirmed mechanically by computers. As well as providing greater assurance around existing, human, mathematical proofs, an application of this technology is to validate mathematical proofs by AI. In this paper, we consider the corresponding problem of certifying statistical inference by AI. We focus on testing a parameter (or regression contrast) under the linear model. We propose a statistical protocol, proof-carrying hypothesis testing, in which an AI produces a test with a formal proof of validity against the specific null hypothesis, design matrix, and assumption class set by the scientist, who withholds the data. An important aspect of the design of the protocol is to confront major tensions and statistical paradoxes which are pertinent to this hypothesis testing problem, namely the Bahadur--Savage theorem, Lindley's paradox, and the notion that ``all models are wrong''. We demonstrate the protocol on thirteen datasets across science, policy, medicine and AI, with finite-sample p-values and e-values derived and machine-checked by AI, finding strong evidence in several cases under declared variance and error bounds. At those sample sizes, asymptotic p-values based on the CLT cannot be supported without further assumptions.
\end{abstract}

\section{Introduction}
The central question motivating this work is: ``how can we trust what an AI has determined to be true based on data?''. This question is presumably on the mind of any person contemplating the use of AI in medical guidance and decisions, criminal investigation and justice, social and economic policy, or scientific research.

Substantial progress in formalisation technology, due in particular to an enormous community effort to build up mathematical theory in Lean, has allowed systematic verification of mathematical proofs by AI. The recent formalisation of Fermat’s Last Theorem \citep{anthropic2026flt}, and the resolution of Navier-Stokes existence and smoothness, a Millennium Prize problem \citep{openai2026navierstokes}, indicate that the capabilities of both technologies --- formalisation and AI --- now extend to some of the hardest mathematical problems.

Possibly dwarfing these efforts is the multilateral investment in AI for science, encompassing national and international programmes \citep{genesis2025eo,dsit2025aiforscience,ec2025aiscience,most2023aiforscience,mext2026aiforscience}, dedicated science initiatives at each of the major AI laboratories \citep{techreview2026openaiscience,anthropic2025aiforscience,techcrunch2025msdiscovery,deepmind2026science}, startups building autonomous laboratories \citep{flagship2025lila,futurehouse2025edison}. Across these programmes, there is a hope in particular that AI could substantially improve analysis of large-scale data \citep{royalsociety2024ai,dsit2025aiforscience}, and that advances in formalisation could certify results \citep{cornelio2026verification,aria2026safeguarded,darpa2026expmath}.

The notion of certifying a statistical analysis by AI is not necessarily very well-defined, and many statisticians would view an attempt to formalise statistical inference as a losing proposition, because of the high degree of ambiguity, judgement and compromise involved in any statistical analysis.

To better define the objective, it may be productive to analyse what proof verification actually comprises. Lean's logic is a dependent type theory \citep{martinlof1982constructive,coquand1988constructions,coquand1990inductive,demoura2021lean4}, in which a proposition is a type, and a proof is a term of this type. Checking a proof is checking that the constructed term is of the declared type. By G\"odel's incompleteness theorems \citep{godel1931unentscheidbare} the system can never prove itself to be consistent, and what has emerged is a product of many iterations deliberately circumventing identified paradoxes (Russell's \citep{russell1908types}, Girard's \citep{hurkens1995girard}).

There is already a substantial literature in Statistics on the foundations of inference, which has also been shaped by the discovery of paradoxes and impossibility theorems, including Hume's problem of induction \citep{hume1748enquiry}, the Bahadur--Savage theorem \citep{bahadur_savage1956}, Lindley's paradox \citep{lindley1957paradox}, Simpson's paradox \citep{simpson1951interaction}, and more. Other tensions which have influenced the field include the notion that `all models are wrong' \citep{box1976science}, motivating model-robust theory \citep{buja2019models}, the use of asymptotic statements for finite sample inference, and the reproducibility crisis \citep{osc2015reproducibility}, motivating e-values \citep{shafer2021testing,grunwald2024safe}. Despite this comprehensive theory there is no computational system in which these tensions and paradoxes are satisfactorily addressed. We think many readers will have implicitly recognised that a mathematically-capable AI may essentially be \emph{necessary} for such a system to work in practice.

In this paper, we present a protocol for hypothesis testing using AI. The central novelty is \emph{proof carrying}: the AI supplies a proof of the validity of its proposal relative to the specific hypothesis testing problem given. A second distinctive feature is that we build the protocol in a way which directly confronts major statistical paradoxes and tensions, mirroring, in a limited way, how modern formalisation technology itself is designed as an answer to logical paradoxes. We focus on the widely encountered problem of testing a parameter under the linear model. 

\section{Related work}
The key novelty of our proposal is that an AI develops and formalises a mathematical statement \emph{within} the statistical protocol and we explain below why this difference over existing proposals is crucial.

There are many existing proposals for using AI for statistical inference on data. These include: agents that choose hypotheses and report p-values, calibration to e-values before combining,  validity of each p-value assumed \citep{huang2025popper}; a human-proved, machine-checked multiple-testing theorem wrapped around LLM-generated analyses, with each test called by a `harness' \citep{sargsyan2025structural}; an agent that proposes candidates while a frozen statistical referee judges them by betting \citep{qu2026propose}; e-processes computed by a fixed procedure over LLM outputs \citep{sadhuka2025evaluator,cho2026release}; betting strategies learned from the data as they arrive, within a function class \citep{podkopaev2023sequential,shekhar2024nonparametric}; and agents that report findings with no statistical guarantee \citep{miao2026fisher,lu2024aiscientist}.

Several other systems aim to certify statistical inference on data more generally. StatWhy and Why3-py verify that a program applies a named hypothesis test in accordance with annotated preconditions, such as the data being normally distributed \citep{kawamoto2025statwhy,tanaka2026why3py}. Tacet, targeting machine-learning leaderboards, is a formalised multiple testing accounting layer over given p-values \citep{abuah2026tacet}. Tea and Tisane choose a test on the analyst's behalf, by checking the preconditions of a fixed collection of classical tests against the data and substituting a rank-based test where a parametric approach is not supported \citep{jun2019tea,jun2022tisane}. The software accompanying the e-value and anytime-valid literature provides sequential tests and confidence sequences whose exact validity is established under different conditions \citep{ly2026safestats,howard2021confseq,lindon2026anytime}. Tools such as statcheck recompute reported p-values from the accompanying test statistics and so verify the arithmetic of a published analysis, not its assumptions \citep{nuijten2016prevalence}. More widely there are processes in science which aim to improve reproducibility of studies, such as replication studies \citep{osc2015reproducibility}, reporting guidelines \citep{schulz2010consort}, and the pre-registration of hypotheses \citep{nosek2018preregistration}, which is highly compatible with our proposal.

In all the above, where there is a theorem (formalised or not) proving validity, it is derived once, before any specific statistical problem is given. This means that the mathematical analysis is not specialised to the problem. A scientist cannot say, ``my errors are a mixture of two normals with unknown weights'' and expect this assumption to have been anticipated by the theory. This is why our protocol allows the AI to propose the test and prove its validity \emph{after} the scientist has presented the problem. 

The protocol recommends e-values, a measure of evidence which can be connected to betting. Our only novelty claim around this concept is its justification through Lindley's paradox, which is mathematically elementary but fundamental to our proposal. For other results and ideas surrounding e-values, see e.g. \citet{shafer2021testing,vovk_wang2021evalues,grunwald2024safe,ramdas2023gametheoretic,ramdas2025hypothesis} and further references.

The protocol also recommends model-robust linear regression, which we have implemented in Lean following \citet{white1980,mackinnon1985,fahrmeir1990,abadie2014fixed,kuchibhotla2018modelfree,kuchibhotla2019allofLR}. In the course of running the protocol in real data examples, several theorems were derived by AI, most of them instances of known results. We contrast these against existing results \citep{hoeffding1963,bennett1962,cui2026compass,bentkus2004hoeffding,pinelis2006binomial,howard2020timeuniform,howard2021timeuniform,derumigny2025navae,kuchibhotla2018modelfree,abadie2014fixed} in Section~\ref{sec:theorems}.

The impetus for this project was news, in the Lean community forum, of the development of the Central Limit Theorem (CLT), eventually merged into the core mathematical library Mathlib in March 2026 \citep{mathlib_clt}. There are several broader initiatives to formalise statistics, including Statlib \citep{Statlib2026}, StatsMLlib \citep{StatsMLlib2026,zhang2026ai4slt,sonoda2026rademacher} and an asymptotic theory formalised by LLM agents \citep{wei2026asymptotic}, as well as individual results \citep{degenne_clt_repo,avigad2017clt,tassarotti2021pac,bagnall2019mlcert}. The focus of the present paper is less formalisation of theory, than the \emph{use} of formalisation to certify statistical inference by AI.

The proposal is based on Lean \citep{demoura2021lean4} and its mathematical library Mathlib \citep{mathlib2020}, and is premised on the availability of an AI system which can both derive and formalise mathematics. Several models now exist to do this \citep{hubert2025alphaproof,ren2025deepseekproverv2,lin2025goedelproverv2,wang2025kimina,achim2025aristotle,anthropic2026flt}.

\section{The proof-carrying hypothesis testing protocol}
\begin{protocolbox}
\begin{center}
\includegraphics[width=\linewidth]{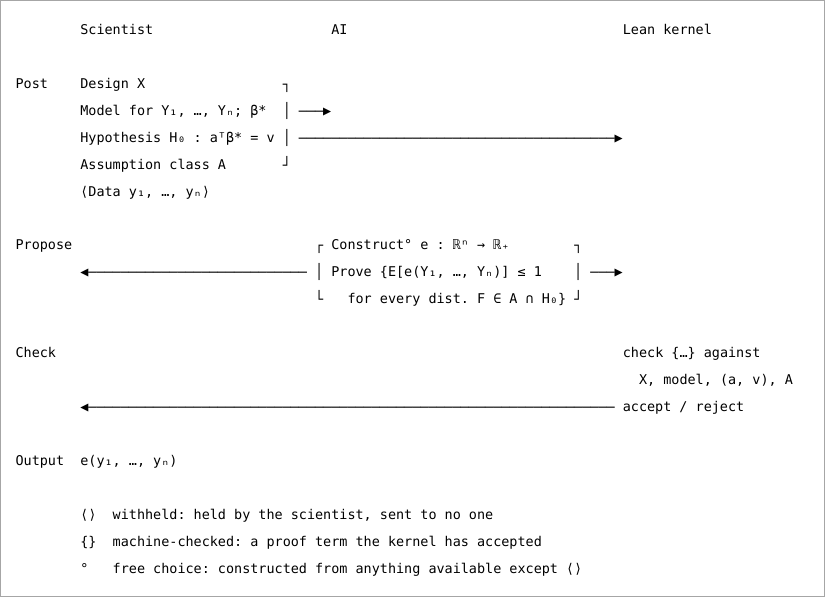}
\caption{Proof-carrying hypothesis testing protocol: message sequence}\label{box:protocol}
\end{center}
\end{protocolbox}

Our proposed protocol is described in Box~\ref{box:protocol}, assuming a design (or ``feature'') matrix $\+X$, responses $Y_1,\dots,Y_n$, null hypothesis $H_0$ and parameter $\beta^*$, all detailed in Section~\ref{sec:modelrobust}. The protocol comprises three parties: a scientist, an AI, and a proof checker, which we will take to be the Lean kernel. The scientist provides the null hypothesis, a (numeric) design matrix and assumption class (e.g. independence, and numeric error and standard deviation bounds). The observed values $y_1,\dots,y_n$ are withheld. The AI returns an e-variable, a non-negative function $e$ of $n$ real arguments, together with a Lean proof that $\E_F[e(Y_1,\dots,Y_n)]\le1$ for every distribution $F$ satisfying $\*A$ and $H_0$ (written $F \in \*A \cap H_0$ hereafter); in constructing $e$ the AI may use the design, the hypothesis, the assumption class, domain knowledge, and any mathematics it can prove, but not the data. The kernel checks the proof against the scientist's posting. The data are then entered and the number $e(y_1,\dots,y_n)$ is output, an e-value for $H_0$.

The proof in the Propose step ensures that $e(y_1,\dots,y_n)$ is a realisation of a valid e-variable: a non-negative function $E=e(Y_1, \ldots, Y_n)$ of the data whose expectation is at most one under every distribution $F$ satisfying $\*A$ and $H_0$ \citep{vovk_wang2021evalues}. A high e-value is regarded as intrinsically strong evidence against $H_0$. If desired, it can be converted into a valid p-value via $p = 1/e$, as by Markov's inequality $\Prob_F(1/E \leq \alpha) \leq \alpha$ for any $\alpha \in [0,1]$ for any distribution $F \in \*A \cap H_0$.

Evidently a similar protocol can ask instead for a p-value $P=p(Y_1, \ldots, Y_n)$ with the guarantee $\Prob_F(P \leq \alpha) \leq \alpha$ for any $\alpha \in [0,1]$ and any distribution $F \in \*A \cap H_0$. Our preference for e-values is explained in Section~\ref{sec:paradoxes}.

What distinguishes the protocol from a statistical package is that the mathematics is not fixed in advance. Each posting defines a mathematical problem, and the AI's e-variable is a theorem ($\E\{e(Y_1, \ldots, Y_n)\} \leq 1$ for all $F \in \*A \cap H_0$) and a proof. As an example of why the AI might adapt its strategy to the design, certain AI-derived bounds in Section~\ref{sec:methods} can be inapplicable when the leverage is too large. 

We have named this protocol by analogy to proof-carrying code \citep{necula1997pcc}, a mechanism in which an ``untrusted code producer must supply with the code a safety proof that attests to the code's adherence to a previously defined safety policy''.

\subsection{Risks}
We perceive the main risks of this protocol to be as follows. The protocol can only be run once on a dataset, which means the assumption class has to be final. If it is too large, no evidence will be found, and if it is too small, the evidence is unreliable. In practice, prior iterations on synthetic data with the AI may be sensible, but the scientist should be wary of divulging properties of the data through this interaction (but the design can be revealed). The protocol holds for a proposal generated independently from $Y$, which may be hard to guarantee for historical data, some derivative of which the AI may have seen in training. However, the proposals are not `black-boxes', they are mathematical statements which can be checked for suspicious targeting. The power of the protocol is a function of the capability of the AI, an inferior model is limited by what it can prove and formalise; also, nothing in the protocol obliges the AI to construct a strong proposal. The posting step in the protocol has a two-level ``specification risk'': the real problem being correctly transcribed into a mathematical hypothesis test; and then the latter being correctly transcribed into Lean. Finally, it may be debatable what is `model' versus `assumption': an important design choice in our implementation of the linear model was to define the model and projection parameter \emph{without} assuming independence (equation~\eqref{eq:projection}, formalised without independence), so that this assumption is clearly signposted in $\*A$. We discuss potential extensions of the protocol to allow multiple proposals and optional continuation in the supplementary material.  

\section{Model-robust regression}
\label{sec:modelrobust}
Linear regression refers to a collection of statistical tools, designed to understand the mechanism by which variables predict an outcome, built around the characteristic equation
\[Y = \+X\beta + e,\]
where $Y \in \R^n$ represents a collection of outcomes, $\+X \in \R^{n \times p}$ holds the values of the corresponding predictor variables, $e \in \R^{n}$ represents the prediction errors, and $\beta \in \R^p$ is a vector of unknown coefficients to be estimated. We consider the ordinary least squares (OLS) estimate,
\[\hat\beta = \argmin_{\beta \in \R^p} \|Y - \+X\beta\|^2 = (\+X^\top \+X)^{-1} \+X^\top Y,\]
when the design matrix $\+X$ is \emph{deterministic}, and the outcomes in $Y$ are random.

We treat the `misspecified' case in which the mean of $Y$ is not necessarily $\+X \beta$ for some $\beta$, i.e., the true underlying relationship between outcome and predictor variables might be nonlinear. This general setting is known in the literature as assumption-lean \citep{berk2021assumptionlean, vansteelandt2022assumptionlean} or model-robust \citep{white1980}, although within this setting treating $\+X$ as deterministic is perhaps atypical \citep{buja2019models, kuchibhotla2021berry}. We have opted for this treatment to align with mainstream use cases, e.g. two-group testing or trend estimation, where this is often the more realistic regime. 

In the model-robust setting, $\hat\beta$ estimates an optimal linear approximation,
\begin{equation}
  \beta^\star
   = \argmin_{\beta\in\R^p}\E\|Y - \+X\beta\|^2
   = (\+X^\top \+X)^{-1}\+X^\top \mu,
   \qquad \mu_i = \E[Y_i],
\label{eq:projection}
\end{equation}
which we take as the target of inference, whether or not the model is well-specified.

We consider hypothesis tests of the general form $H_0: a^{\top} \beta^* = v$, where the contrast $a$ and value $v$ are given. For example, if $\beta^*$ contains two coefficients, we could pick $v=0$, and $a = (1,0)^{\top}$ or $a = (1,-1)^{\top}$ to test respectively whether the first coefficient is zero or the two coefficients are equal.

Estimation of the mean is a special case of the (misspecified) linear model $p=1$ with $\+X=(1,\dots,1)^\top$, in which $\hat\beta$ is the sample mean and $\beta^\star$ the average of the $\mu_i$. The Welch t-test for the difference in the mean outcomes of two groups, certainly the most frequently performed statistical procedure in science, also arises as a special case (Appendix~\ref{app:welch}).

\section{Protocol demonstration}
\label{sec:methods}
\begin{table}[t]
\centering
\caption{Theorems behind Figure~\ref{fig:realdata}, derived and machine-checked as part of the protocol demonstration.}
\label{tab:theorems}
\footnotesize
\setlength{\tabcolsep}{4pt}
\renewcommand{\arraystretch}{1.15}
\begin{tabular}{@{}l >{\raggedright\arraybackslash}p{4.1cm} >{\raggedright\arraybackslash}p{4.2cm} >{\raggedright\arraybackslash}p{3.3cm}@{}}
\toprule
method & assumption class$^{\ddagger}$ & p-value theorem & e-value theorem \\
\midrule
Hoeffding      & error upper bounds & \texttt{hoeffding\_tail} & \texttt{hoeffding\_evalue} \\
\addlinespace[3pt]
Bernstein      & error and variance upper bounds & \texttt{bernstein\_tail} & \texttt{bernstein\_evalue} \\
\addlinespace[3pt]
two-point      & error and variance upper bounds & \texttt{two\_point\_tail} & \texttt{two\_point\_evalue} \\
\addlinespace[3pt]
normal approx.$^{*}$ & variance range; third and fourth moment upper bounds & \texttt{finiteN\_tail\_\allowbreak twoSided\_\allowbreak cantelli} & \texttt{calibrate\_pvalue} (calibrated from p-value) \\
\addlinespace[3pt]
asymptotic$^{\dagger}$ & moment conditions; $n \rightarrow \infty$ & \texttt{hc0\_pvalue\_\allowbreak conservative} & N/A \\
\bottomrule
\end{tabular}

{\small $^{*}$Berry--Esseen formalised elsewhere \citep{yan2026probabilityapproximation}; constants not formalised (see Section~\ref{sec:data}). $^{\dagger}$Asymptotics not allowed within the protocol. $^{\ddagger}$Independence throughout.}
\end{table}

\subsection{Theorems generated}
\label{sec:theorems}
In implementing the protocol on 13 real data examples, several theorems were derived and formalised using AI, as summarised in Table~\ref{tab:theorems}. 

The asymptotic p-value, implemented for heteroscedasticity-consistent standard errors HC0--HC3 \citep{white1980,mackinnon1985}, closely followed the analysis in \citet{kuchibhotla2018modelfree}; the full treatment of HC0--HC3 under misspecification and deterministic design is not in the literature. The normal approximation is a finite-sample version of this argument which replaces the Lindeberg CLT (implemented here) with a Berry-Esseen CLT (implemented elsewhere, \citealp{yan2026probabilityapproximation}). The closest existing result is \citet{derumigny2025navae}. Several human-AI iterations were necessary to remove the AI's insisted bound on misspecification, ultimately leading to a new result. The p-value is converted to an e-value using the standard calibration (formalised) $e=1/(2\sqrt{p})$ \citep{vovk_wang2021evalues}. 

The Hoeffding and Bernstein p-values apply the classical exponential-moment bounds \citep{hoeffding1963,bennett1962} to the error in the contrast $a^{\top}\hat\beta$, a weighted sum of independent bounded errors appearing in \citet[Example 9.4.3]{cui2026compass} for a correctly specified model. The AI derived and formalised both, proving Bennett's moment-generating-function lemma from first principles, since Mathlib provides Hoeffding's lemma but not Bennett's. The `two-point' route, relying on a two-point moment generating function bound, see e.g. \citet[Lemma 3.2]{pinelis2006binomial}, was suggested to us by Arun Kuchibhotla. The statement in terms of a linear regression contrast appears to be new, but is a direct application of \citet[Theorem 2.1]{bentkus2004hoeffding}.

The e-values of all three routes are the fixed-exponent e-variables of the same inequalities \citep{howard2020timeuniform}, averaged over a grid of exponents declared before the data are seen \citep[Theorem 2]{howard2021timeuniform}.

Some (human) insight is given about the proof techniques in the supplementary material, Appendix~\ref{app:methods}.

\subsection{Data}
\label{sec:data}
\begin{figure}[t]
\begin{center}
{\scriptsize
\tikz{\node[m na]{};}\, normal approx\hspace{1.6em}%
\tikz{\node[m as]{};}\, asymptotic\hspace{1.6em}%
\tikz{\node[m rep]{};}\, reported\hspace{1.6em}%
\tikz{\node[m mc]{};}\, MC search\hspace{1.6em}%
\tikz{\node[m bn]{};}\, two-point\hspace{1.6em}%
\tikz{\node[m be]{};}\, Bernstein\hspace{1.6em}%
\tikz{\node[m ho]{};}\, Hoeffding\par}
\resizebox{\textwidth}{!}{%
\begin{tikzpicture}[xscale=0.6, yscale=1.0]
\input{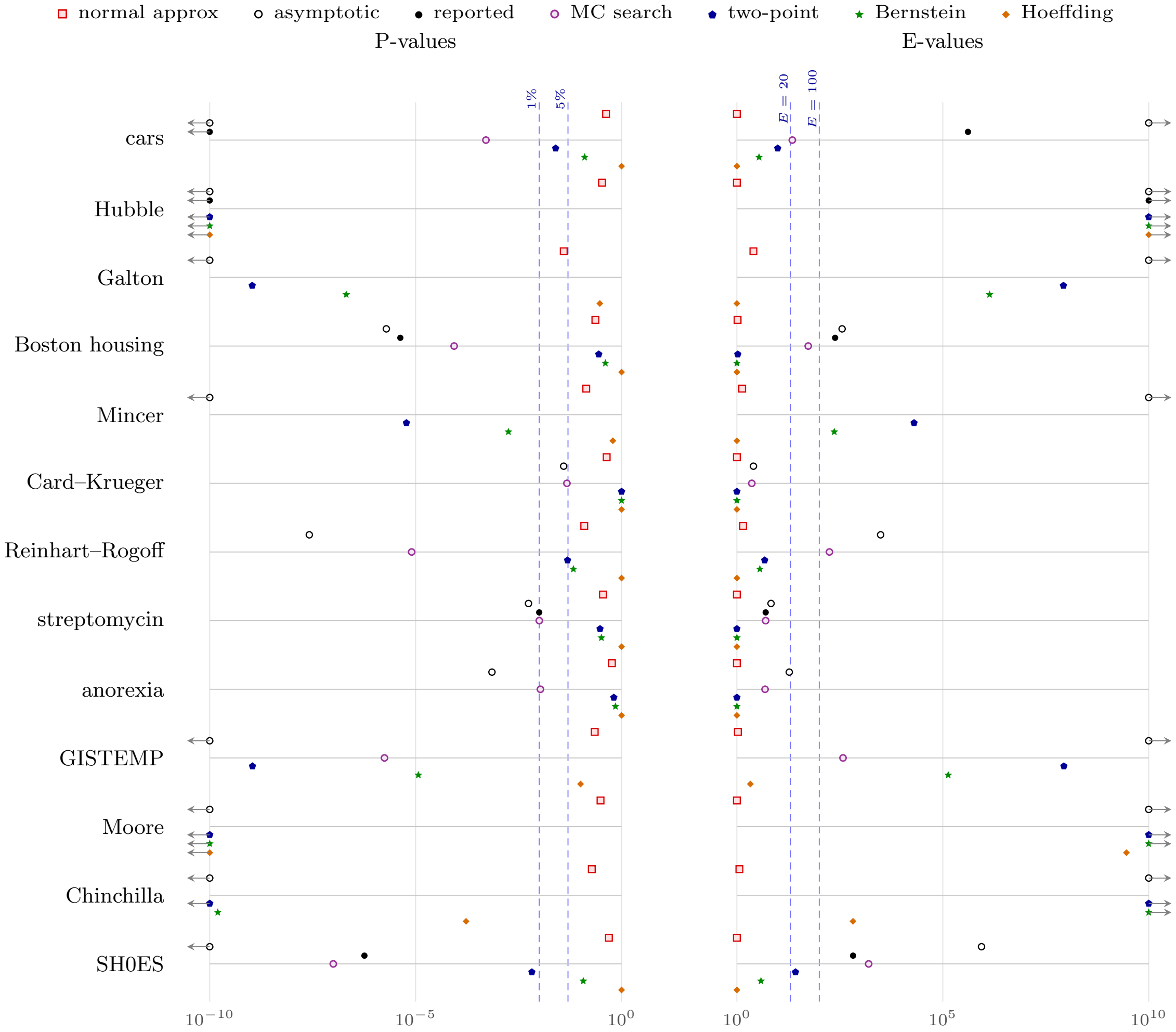}
\end{tikzpicture}}
\end{center}
\caption{P-values (left, log-scale, further left is more significant; axis censored at $10^{-10}$, an arrow indicating the value lies beyond) and e-values (right, log-scale, further right is more significant; axis censored at $10^{10}$, an arrow indicating the corresponding value lies beyond). For the reported, asymptotic and normal-approximation routes the e-value shown is the calibrated value $1/(2\sqrt{p})$ \citep{vovk_wang2021evalues}; for Hoeffding, Bernstein and two-point it is the mixture e-value of the route itself. The MC search marker is absent where the search found no member of the class reaching the observed statistic, providing no useful upper bound on the corresponding p-value. Dashed lines: significance levels $5\%$ and $1\%$, and the corresponding Markov thresholds $E=20$ and $E=100$.}
\label{fig:realdata}
\end{figure}

In this section we demonstrate the protocol on 13 datasets. In each case, we imagine we were the scientist looking at the data for the first time, with a relevant null hypothesis and contextual knowledge. Our assumption class always contains independence, and assumptions are selected extremely conservatively (with an exception explained below). For example, for Galton's data on children's and parents' heights (the discovery of regression to the mean), we assume errors of at most 18 inches with standard deviation at most 4.5 inches. The assumptions chosen for each dataset are given in the supplementary material. 

The protocol is stated assuming one AI proposal and we discuss briefly how this could be extended to multiple agents in the supplementary material (Appendix~\ref{app:betting}). In the following experiments, multiple proposals are presented simply to allow a method comparison. 

The datasets were selected to cover consequential linear regressions across science, policy, medicine and AI, alongside standard pedagogical examples, with a public source for each analysis. We take a p-value to have been reported only if it is printed in some public source (sources given in the supplementary material). If an interval was printed, we select the upper bound. The datasets and assumptions-per-dataset are described in Appendix~\ref{app:datasets}.

The proof-carrying e-values and p-values derived by AI are shown in Figure~\ref{fig:realdata}, p-values on the left, and e-values on the right, on a log-scale, alongside the reported values, the Monte Carlo search, and the asymptotic p-values. The asymptotic validity of the asymptotic p-values is formalised, but these are not allowable within the protocol. An arrow indicates that the corresponding value lies beyond the plotting region and is extreme.

The exception mentioned above is the normal-approximation route and the accompanying Monte Carlo search, which are instead evaluated under stringent assumptions (equal variances, Gaussian moment ratios). This has two purposes. The first is to show that the normal-approximation route adopted (numerator/denominator split, Berry-Esseen above, Cantelli below) is not competitive. This also explains why we have calculated the bounds using the best constants available in the literature \citep{shevtsova2014doklady,shevtsova2017nagaev} rather than what has currently been formalised (a constant of $30$, \citealp{yan2026probabilityapproximation}). The second is to demonstrate that several of the (extreme) asymptotic p-values cannot be supported based on \emph{any} central limit theorem without some further assumption. We have conducted a search over the assumption class, and report the lowest p-value found, computed by Monte Carlo with precise error bounds; the class limit is at least this value.

Conclusions which can be drawn from these experiments are: the use of asymptotic p-values for any of the (finite) sample sizes encountered in our examples is not supported by a central limit theorem, unless assumptions beyond moments, such as Gaussian shape, are made; machine-checked routes report strong e-value and p-value evidence in several cases; the best performing method however was suggested to us by an expert and not AI, and indeed repeated human input also brought material improvements to the normal-approximation route allowing us to lose a misspecification tolerance; the choice of assumption class (e.g. moment versus error bounds) has large implications for the result and must be declared, well-motivated and conservative.

Finally, the demonstration departs from the protocol in considering datasets which are likely to have either entered, or at least not to be independent from, the data used to train AI. The bounds derived are generic, which limits what can have been gained, but in general this would compromise the validity of the hypothesis test.

\section{Design principles}
\label{sec:paradoxes}
The proof-carrying protocol has three design choices, model-robust versus well-specified, assumption class versus asymptotics, e-values versus p-values, direct answers to existing tensions and paradoxes in Statistics which we now discuss.

The implementation of model-robust theory is an answer to Box's famous ``all models are wrong'' \citep{box1976science}, as $\beta^*$ is formally defined under only the assumption that the $Y_1, \ldots, Y_n$ follow \emph{some} joint distribution with finite mean. A disadvantage of this approach is that $\beta^*$ loses some interpretability, the risk of which is perhaps well-illustrated with Simpson's paradox. The conclusion that boys perform better than girls, when in fact they pick easier subjects, as the hidden subject covariate is left out of the design, gets labelled as `robustness' to missing covariates, rather than a modelling error \citep{buja2019models2}.

The Bahadur--Savage theorem \citep{bahadur_savage1956} (Lean statement below) motivates our preference for an explicit assumption class, over asymptotic p- or e-values. This result demonstrates that finite-sample inference about a mean (and by extension the parameters of a linear regression), is futile without assumptions. A p-value which is valid for any distribution with mean $\mu_0$ has no power to detect any deviation from $\mu_0$. 
\begin{center}
\includegraphics[width=\linewidth]{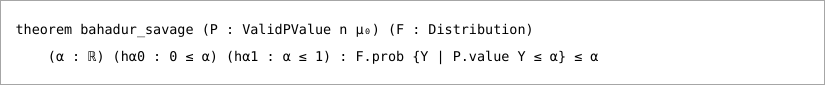}
\end{center}
A corresponding result holds for e-values since any valid e-value provides a valid p-value. In view of this theorem, we have failed to make asymptotic p- or e-values possible within a formal framework, each of our attempts somehow exposing an assumption either unrealistic (e.g. data exactly or almost exactly Gaussian) or providing unusable bounds (see Section~\ref{sec:methods}).

Lindley's paradox \citep{lindley1957paradox} (Lean statement below) motivates our preference for e-values. Given i.i.d. $\text{normal}(\mu, \sigma^2)$ data in which we are testing $H_0: \mu = \mu_0$, it is possible for data to simultaneously exhibit an arbitrarily small p-value ($p$) for $H_0$ and an arbitrarily high posterior ($\pi$) for $H_0$, even though $H_0$ and $H_1$ were equally likely a priori ($c=1/2$ below) and $\mu$ is uniformly distributed over some interval around $\mu_0$ under $H_1$ ($[\mu_0 - l, \mu_0 + l]$, below).

\begin{center}
\includegraphics[width=\linewidth]{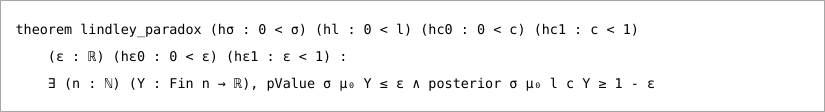}
\end{center}
The e-value $e = p_{1}(y_1, \ldots, y_n)/p_0(y_1, \ldots, y_n)$, where $p_1$ and $p_0$ are the marginal likelihoods of the data under each hypothesis 1) is valid (\lstinline|eValue_isValidEValue|), 2) is equivalent in the sense $p = \Prob(E \geq e \mid H_0)$ (\lstinline|pValue_eq_survival|), and 3) satisfies $e = (1-\pi)/\pi$ (\lstinline|eValue_equiv_posterior|). We cannot make both $\pi$ and $e$ arbitrarily large, so this e-value does not yield the paradox. Points 2) and 3) are mathematically straightforward, but we were surprised not to find them in the literature. E-values may therefore provide a reasonable compromise between frequentist and Bayesian approaches: evidence against $H_0$ can be established without an explicit model for $H_1$, but is in less direct conflict with the Bayesian conclusion when $H_1$ is made explicit. For further discussion see \citet{shafer2011test}, \citet[\S9]{grunwald2024safe} and \citet{bickel2026bayes}.

\section{Conclusion}
We have presented a statistical protocol, proof-carrying hypothesis testing, in which an AI produces a test and a formal proof of validity against a statistical problem set by the scientist, who withholds the data. In a demonstration on thirteen datasets, the AI derived and formalised finite-sample p-values and e-values for regression contrasts under declared error and variance bounds, finding strong evidence in several cases. At those sample sizes, asymptotic p-values based on the CLT cannot be supported without further assumptions.

Two qualifications should be made. The best-performing route was suggested to us by an expert rather than by the AI, and although validity is guaranteed, the \emph{power} of the protocol is in general a function of the mathematical capability of the AI. Second, the demonstration departs from the protocol in considering datasets which are likely to have either entered, or at least not to be independent from, the data used to train AI.

A problem we have not solved is how asymptotic theory, central to statistical reasoning, could be used within a practical system of formal inference. Attempts to extract when `$n$ is large enough' from an asymptotic proof may fail, for example, when a step invokes a relationship between two entire sequences, $(a_m \rightarrow 0) \Rightarrow (b_m \rightarrow 0)$ so that $a_n$ being small for the specific sample size $n$ says nothing about $b_n$ being small. Proof mining \citep{kohlenbach2008applied} and metastability \citep{tao2007softhard} provide more sophisticated approaches for extracting finite-sample statements from asymptotic proofs, and whether these could bring acceptable guarantees on real data is an open question.

\section*{Acknowledgements}
The authors are grateful for immensely helpful discussions with Arun Kuchibhotla. Patrick Rubin-Delanchy and Andrew Jones also gratefully acknowledge funding by the EPSRC programme grant Network Stochastic Processes and Time Series (NeST), EP/X002195/1.

\section*{AI use statement}
The authors take full responsibility for the content of the paper and code.

We have made extensive use of AI in this project, but \emph{no prose} in the main document is written by AI, and in the supplementary material only one section is written by AI, containing the derivations for an AI-calculated bound, and is clearly marked. AI was used for editing, feedback, data analysis including R scripts and Monte Carlo search, ideation, the figures and literature search, with every reference checked against its source.

Apart from formalising the proposals, obviously done by AI (that is the point of the paper), formalising supporting theory around the protocol was also substantially assisted by AI. This was alongside months of human coding and editing. The models Claude Opus 4.8, Fable 5, Fable 5.1, and Aristotle were used to write mathematical documents, followed by instruction files, then implemented in Lean, and then machine-checked.

To give a sense of the labour involved in human auditing, iterations over our code from 12 June to 20 July 2026 gave: Clt $1{,}323 \rightarrow 1{,}040$ lines ($-21\%$); Ols $7{,}786 \rightarrow 4{,}170$ ($-46\%$); ClassicalOls $1{,}196 \rightarrow 1{,}092$ ($-9\%$); total $10{,}305 \rightarrow 6{,}302$ ($-39\%$); theorems and lemmas $209 \rightarrow 225$ (density about $49 \rightarrow 28$ lines per theorem).

\section*{Code}
Lean code and all other materials to reproduce experiments available at \url{https://github.com/patrickrd/proof_carrying_hypothesis_testing}.

\bibliographystyle{plainnat}
\bibliography{refs}

\begin{thebibliography}{119}
\providecommand{\natexlab}[1]{#1}
\providecommand{\url}[1]{\texttt{#1}}
\expandafter\ifx\csname urlstyle\endcsname\relax
  \providecommand{\doi}[1]{doi: #1}\else
  \providecommand{\doi}{doi: \begingroup \urlstyle{rm}\Url}\fi

\bibitem[Abadie et~al.(2014)Abadie, Imbens, and Zheng]{abadie2014fixed}
Alberto Abadie, Guido~W. Imbens, and Fanyin Zheng.
\newblock Inference for misspecified models with fixed regressors.
\newblock \emph{Journal of the American Statistical Association}, 109\penalty0
  (508):\penalty0 1601--1614, 2014.

\bibitem[Abadie et~al.(2020)Abadie, Athey, Imbens, and
  Wooldridge]{abadie2020sampling}
Alberto Abadie, Susan Athey, Guido~W. Imbens, and Jeffrey~M. Wooldridge.
\newblock Sampling-based versus design-based uncertainty in regression
  analysis.
\newblock \emph{Econometrica}, 88\penalty0 (1):\penalty0 265--296, 2020.

\bibitem[Abuah(2026)]{abuah2026tacet}
Chik{\'e} Abuah.
\newblock Tacet: A language and type system for automatic statistical validity
  accounting.
\newblock \emph{arXiv preprint arXiv:2608.27451}, 2026.

\bibitem[Achim et~al.(2025)Achim, Best, Bietti, et~al.]{achim2025aristotle}
Tudor Achim, Alex Best, Alberto Bietti, et~al.
\newblock Aristotle: {IMO}-level automated theorem proving, 2025.

\bibitem[{Advanced Research and Invention Agency}(2026)]{aria2026safeguarded}
{Advanced Research and Invention Agency}.
\newblock Safeguarded {AI}.
\newblock Programme page,
  \url{https://www.aria.org.uk/opportunity-spaces/mathematics-for-safe-ai/safeguarded-ai/},
  2026.
\newblock Accessed 22 September 2026.

\bibitem[{Anthropic}(2025)]{anthropic2025aiforscience}
{Anthropic}.
\newblock {AI} for {S}cience program.
\newblock \url{https://www.anthropic.com/news/ai-for-science-program}, 2025.
\newblock 5 May 2025.

\bibitem[{Anthropic}(2026)]{anthropic2026flt}
{Anthropic}.
\newblock Formalizing {F}ermat's {L}ast {T}heorem.
\newblock
  \url{https://www.anthropic.com/research/formalizing-fermats-last-theorem},
  2026.
\newblock 4 September 2026.

\bibitem[Avigad et~al.(2017)Avigad, H{\"o}lzl, and Serafin]{avigad2017clt}
Jeremy Avigad, Johannes H{\"o}lzl, and Luke Serafin.
\newblock A formally verified proof of the central limit theorem.
\newblock \emph{Journal of Automated Reasoning}, 59\penalty0 (4):\penalty0
  389--423, 2017.
\newblock \doi{10.1007/s10817-017-9404-x}.

\bibitem[Bagnall and Stewart(2019)]{bagnall2019mlcert}
Alexander Bagnall and Gordon Stewart.
\newblock Certifying the true error: Machine learning in {Coq} with verified
  generalization guarantees.
\newblock In \emph{Proceedings of the AAAI Conference on Artificial
  Intelligence (AAAI-19)}, volume~33, pages 2662--2669, 2019.
\newblock \doi{10.1609/aaai.v33i01.33012662}.

\bibitem[Bahadur and Savage(1956)]{bahadur_savage1956}
R.~R. Bahadur and L.~J. Savage.
\newblock The nonexistence of certain statistical procedures in nonparametric
  problems.
\newblock \emph{The Annals of Mathematical Statistics}, 27\penalty0
  (4):\penalty0 1115--1122, 1956.
\newblock \doi{10.1214/aoms/1177728077}.

\bibitem[Bennett(1962)]{bennett1962}
George Bennett.
\newblock Probability inequalities for the sum of independent random variables.
\newblock \emph{Journal of the American Statistical Association}, 57\penalty0
  (297):\penalty0 33--45, 1962.

\bibitem[Bentkus(2004)]{bentkus2004hoeffding}
Vidmantas Bentkus.
\newblock On {Hoeffding}'s inequalities.
\newblock \emph{The Annals of Probability}, 32\penalty0 (2):\penalty0
  1650--1673, 2004.
\newblock \doi{10.1214/009117904000000360}.
\newblock arXiv:math/0410159.

\bibitem[Berk et~al.(2021)Berk, Buja, Brown, George, Kuchibhotla, Su, and
  Zhao]{berk2021assumptionlean}
Richard Berk, Andreas Buja, Lawrence Brown, Edward George, Arun~Kumar
  Kuchibhotla, Weijie Su, and Linda Zhao.
\newblock Assumption lean regression.
\newblock \emph{The American Statistician}, 75\penalty0 (1):\penalty0 76--84,
  2021.

\bibitem[Besiroglu et~al.(2024)Besiroglu, Erdil, Barnett, and
  You]{besiroglu2024}
Tamay Besiroglu, Ege Erdil, Matthew Barnett, and Josh You.
\newblock Chinchilla scaling: A replication attempt.
\newblock arXiv:2404.10102, 2024.

\bibitem[Bickel(2026)]{bickel2026bayes}
David~R. Bickel.
\newblock The {B}ayes e-value: Testing by betting given a prior probability of
  the null hypothesis.
\newblock \emph{Journal of Statistical Theory and Practice}, 20\penalty0
  (4):\penalty0 110, 2026.
\newblock \doi{10.1007/s42519-026-00600-4}.

\bibitem[Box(1976)]{box1976science}
George E.~P. Box.
\newblock Science and statistics.
\newblock \emph{Journal of the American Statistical Association}, 71\penalty0
  (356):\penalty0 791--799, 1976.
\newblock \doi{10.1080/01621459.1976.10480949}.

\bibitem[Buja et~al.(2019{\natexlab{a}})Buja, Brown, Berk, George, Pitkin,
  Traskin, Zhang, and Zhao]{buja2019models}
Andreas Buja, Lawrence Brown, Richard Berk, Edward George, Emil Pitkin, Mikhail
  Traskin, Kai Zhang, and Linda Zhao.
\newblock Models as approximations {I}: Consequences illustrated with linear
  regression.
\newblock \emph{Statistical Science}, 34\penalty0 (4):\penalty0 523--544,
  2019{\natexlab{a}}.

\bibitem[Buja et~al.(2019{\natexlab{b}})Buja, Brown, Kuchibhotla, Berk, George,
  and Zhao]{buja2019models2}
Andreas Buja, Lawrence Brown, Arun~Kumar Kuchibhotla, Richard Berk, Edward
  George, and Linda Zhao.
\newblock Models as approximations {II}: A model-free theory of parametric
  regression.
\newblock \emph{Statistical Science}, 34\penalty0 (4):\penalty0 545--565,
  2019{\natexlab{b}}.
\newblock \doi{10.1214/18-STS694}.

\bibitem[Card and Krueger(1994)]{card1994}
David Card and Alan~B. Krueger.
\newblock Minimum wages and employment: A case study of the fast-food industry
  in {New Jersey} and {Pennsylvania}.
\newblock \emph{American Economic Review}, 84\penalty0 (4):\penalty0 772--793,
  1994.

\bibitem[Cho and Sun(2026)]{cho2026release}
Young~Hyun Cho and Will~Wei Sun.
\newblock When should an {AI} workflow release? always-valid inference for
  black-box generate-verify systems.
\newblock \emph{arXiv preprint arXiv:2605.12947}, 2026.

\bibitem[Coquand and Huet(1988)]{coquand1988constructions}
Thierry Coquand and G{\'e}rard Huet.
\newblock The calculus of constructions.
\newblock \emph{Information and Computation}, 76\penalty0 (2--3):\penalty0
  95--120, 1988.
\newblock \doi{10.1016/0890-5401(88)90005-3}.

\bibitem[Coquand and Paulin(1990)]{coquand1990inductive}
Thierry Coquand and Christine Paulin.
\newblock Inductively defined types.
\newblock In \emph{COLOG-88}, Lecture Notes in Computer Science, pages 50--66.
  Springer, 1990.
\newblock \doi{10.1007/3-540-52335-9_47}.

\bibitem[Cornelio et~al.(2026)Cornelio, Ito, Cory-Wright, Dash, and
  Horesh]{cornelio2026verification}
Cristina Cornelio, Takuya Ito, Ryan Cory-Wright, Sanjeeb Dash, and Lior Horesh.
\newblock The need for verification in artificial intelligence-driven
  scientific discovery.
\newblock \emph{Philosophical Transactions of the Royal Society A},
  384\penalty0 (2317):\penalty0 20240591, 2026.
\newblock \doi{10.1098/rsta.2024.0591}.

\bibitem[Cui(2026)]{cui2026compass}
Eliuvish~Han Cui.
\newblock The statistical compass: From data to decision, from measure to
  meaning.
\newblock arXiv:2606.11282, 2026.
\newblock Textbook/monograph working manuscript, 669 pages, submitted 9 June
  2026; Example 9.4.3.

\bibitem[de~Moura and Ullrich(2021)]{demoura2021lean4}
Leonardo de~Moura and Sebastian Ullrich.
\newblock The {Lean} 4 theorem prover and programming language.
\newblock In \emph{Automated Deduction -- CADE 28}, Lecture Notes in Computer
  Science, pages 625--635. Springer, 2021.
\newblock \doi{10.1007/978-3-030-79876-5_37}.

\bibitem[{Defense Advanced Research Projects Agency}(2026)]{darpa2026expmath}
{Defense Advanced Research Projects Agency}.
\newblock {expMath}: Exponentiating mathematics.
\newblock Program page,
  \url{https://www.darpa.mil/research/programs/expmath-exponential-mathematics},
  2026.
\newblock Accessed 22 September 2026.

\bibitem[Degenne(2023)]{degenne_clt_repo}
R{\'e}my Degenne.
\newblock {CLT}: Proof of the central limit theorem in {Lean}.
\newblock GitHub repository, \url{https://github.com/RemyDegenne/CLT}, 2023.
\newblock README: the CLT for i.i.d.\ real-valued random variables is complete
  and upstreamed to Mathlib. Accessed 21 September 2026.

\bibitem[{Department for Science, Innovation and
  Technology}(2025)]{dsit2025aiforscience}
{Department for Science, Innovation and Technology}.
\newblock {AI} for {S}cience {S}trategy.
\newblock Technical report, UK Government, 2025.
\newblock 20 November 2025; deposited paper DEP2025-0762.

\bibitem[Derumigny et~al.(2025)Derumigny, Girard, and
  Guyonvarch]{derumigny2025navae}
Alexis Derumigny, Lucas Girard, and Yannick Guyonvarch.
\newblock Can we have it all? {N}on-asymptotically valid and asymptotically
  exact confidence intervals for expectations and linear regressions.
\newblock arXiv:2507.16776, 2025.
\newblock v2, 23 July 2025.

\bibitem[{European Commission}(2025)]{ec2025aiscience}
{European Commission}.
\newblock A {European} strategy for artificial intelligence in science.
\newblock COM(2025) 724, 8 October 2025;
  \url{https://research-and-innovation.ec.europa.eu/strategy/strategy-research-and-innovation/our-digital-future/european-ai-science-strategy_en},
  2025.
\newblock RAISE pilot launched 3 November 2025 with EUR 107 million under
  Horizon Europe.

\bibitem[Fahrmeir(1990)]{fahrmeir1990}
Ludwig Fahrmeir.
\newblock Maximum likelihood estimation in misspecified generalized linear
  models.
\newblock \emph{Statistics}, 21\penalty0 (4):\penalty0 487--502, 1990.

\bibitem[{Flagship Pioneering}(2025)]{flagship2025lila}
{Flagship Pioneering}.
\newblock Flagship {P}ioneering unveils {L}ila {S}ciences to build
  superintelligence in science.
\newblock Press release,
  \url{https://www.flagshippioneering.com/news/press-release/flagship-pioneering-unveils-lila-sciences-to-build-superintelligence-in-science},
  2025.
\newblock 10 March 2025.

\bibitem[Freedman et~al.(2001)]{freedman2001hst}
Wendy~L. Freedman et~al.
\newblock Final results from the {Hubble} {Space} {Telescope} {Key} {Project}
  to measure the {Hubble} constant.
\newblock \emph{The Astrophysical Journal}, 553:\penalty0 47--72, 2001.

\bibitem[{FutureHouse}(2025)]{futurehouse2025edison}
{FutureHouse}.
\newblock Announcing {E}dison {S}cientific.
\newblock
  \url{https://www.futurehouse.org/research-announcements/announcing-edison-scientific},
  2025.
\newblock 5 November 2025.

\bibitem[Galton(1886)]{galton1886}
Francis Galton.
\newblock Regression towards mediocrity in hereditary stature.
\newblock \emph{Journal of the Anthropological Institute of Great Britain and
  Ireland}, 15:\penalty0 246--263, 1886.

\bibitem[{GISTEMP Team}(2026)]{gistemp2026}
{GISTEMP Team}.
\newblock {GISS} surface temperature analysis ({GISTEMP}), version 4.
\newblock NASA Goddard Institute for Space Studies,
  \url{https://data.giss.nasa.gov/gistemp/}, 2026.
\newblock Accessed September 2026.

\bibitem[G{\"o}del(1931)]{godel1931unentscheidbare}
Kurt G{\"o}del.
\newblock {\"U}ber formal unentscheidbare {S}{\"a}tze der {P}rincipia
  {M}athematica und verwandter {S}ysteme {I}.
\newblock \emph{Monatshefte f{\"u}r Mathematik und Physik}, 38:\penalty0
  173--198, 1931.
\newblock \doi{10.1007/BF01700692}.

\bibitem[{Google DeepMind}(2026)]{deepmind2026science}
{Google DeepMind}.
\newblock Science: unlocking a new era of discovery with {AI}.
\newblock \url{https://deepmind.google/science/}, 2026.
\newblock Accessed 25 September 2026.

\bibitem[Gr{\"u}nwald et~al.(2024)Gr{\"u}nwald, de~Heide, and
  Koolen]{grunwald2024safe}
Peter Gr{\"u}nwald, Rianne de~Heide, and Wouter Koolen.
\newblock Safe testing.
\newblock \emph{Journal of the Royal Statistical Society Series B: Statistical
  Methodology}, 86\penalty0 (5):\penalty0 1091--1128, 2024.
\newblock \doi{10.1093/jrsssb/qkae011}.

\bibitem[Hand et~al.(1993)Hand, Daly, Lunn, McConway, and Ostrowski]{hand1993}
D.~J. Hand, F.~Daly, A.~D. Lunn, K.~J. McConway, and E.~Ostrowski.
\newblock \emph{A Handbook of Small Data Sets}.
\newblock Chapman \& Hall, 1993.

\bibitem[Harrison and Rubinfeld(1978)]{harrison1978}
David Harrison and Daniel~L. Rubinfeld.
\newblock Hedonic housing prices and the demand for clean air.
\newblock \emph{Journal of Environmental Economics and Management}, 5:\penalty0
  81--102, 1978.

\bibitem[Herndon et~al.(2014)Herndon, Ash, and Pollin]{herndon2014}
Thomas Herndon, Michael Ash, and Robert Pollin.
\newblock Does high public debt consistently stifle economic growth? {A}
  critique of {Reinhart} and {Rogoff}.
\newblock \emph{Cambridge Journal of Economics}, 38\penalty0 (2):\penalty0
  257--279, 2014.

\bibitem[Hoeffding(1963)]{hoeffding1963}
Wassily Hoeffding.
\newblock Probability inequalities for sums of bounded random variables.
\newblock \emph{Journal of the American Statistical Association}, 58\penalty0
  (301):\penalty0 13--30, 1963.

\bibitem[Hoffmann et~al.(2022)]{hoffmann2022}
Jordan Hoffmann et~al.
\newblock Training compute-optimal large language models.
\newblock arXiv:2203.15556, 2022.

\bibitem[Howard(2021)]{howard2021confseq}
Steven~R. Howard.
\newblock confseq: Confidence sequences and uniform boundaries.
\newblock Python and R library, version 0.0.11,
  \url{https://github.com/gostevehoward/confseq}, 2021.
\newblock Accessed 21 September 2026.

\bibitem[Howard et~al.(2020)Howard, Ramdas, McAuliffe, and
  Sekhon]{howard2020timeuniform}
Steven~R. Howard, Aaditya Ramdas, Jon McAuliffe, and Jasjeet Sekhon.
\newblock Time-uniform {C}hernoff bounds via nonnegative supermartingales.
\newblock \emph{Probability Surveys}, 17:\penalty0 257--317, 2020.
\newblock \doi{10.1214/18-PS321}.

\bibitem[Howard et~al.(2021)Howard, Ramdas, McAuliffe, and
  Sekhon]{howard2021timeuniform}
Steven~R. Howard, Aaditya Ramdas, Jon McAuliffe, and Jasjeet Sekhon.
\newblock Time-uniform, nonparametric, nonasymptotic confidence sequences.
\newblock \emph{The Annals of Statistics}, 49\penalty0 (2):\penalty0
  1055--1080, 2021.
\newblock \doi{10.1214/20-AOS1991}.

\bibitem[Huang et~al.(2025)Huang, Jin, Li, Li, Cand{\`e}s, and
  Leskovec]{huang2025popper}
Kexin Huang, Ying Jin, Ryan Li, Michael~Y. Li, Emmanuel Cand{\`e}s, and Jure
  Leskovec.
\newblock Automated hypothesis validation with agentic sequential
  falsifications.
\newblock In \emph{Proceedings of the 42nd International Conference on Machine
  Learning (ICML 2025)}, volume 267 of \emph{Proceedings of Machine Learning
  Research}, pages 25372--25437. PMLR, 2025.

\bibitem[Hubble(1929)]{hubble1929}
Edwin Hubble.
\newblock A relation between distance and radial velocity among extra-galactic
  nebulae.
\newblock \emph{Proceedings of the National Academy of Sciences}, 15\penalty0
  (3):\penalty0 168--173, 1929.

\bibitem[Hubert et~al.(2025)Hubert, Mehta, Sartran,
  et~al.]{hubert2025alphaproof}
Thomas Hubert, Rishi Mehta, Laurent Sartran, et~al.
\newblock Olympiad-level formal mathematical reasoning with reinforcement
  learning.
\newblock \emph{Nature}, 651\penalty0 (8106):\penalty0 607--613, 2025.
\newblock \doi{10.1038/s41586-025-09833-y}.

\bibitem[Hume(1748)]{hume1748enquiry}
David Hume.
\newblock An enquiry concerning human understanding.
\newblock In \emph{The Clarendon Edition of the Works of David Hume}. Oxford
  University Press, 1748.
\newblock \doi{10.1093/oseo/instance.00032980}.
\newblock Clarendon edition; first published 1748.

\bibitem[Hurkens(1995)]{hurkens1995girard}
Antonius J.~C. Hurkens.
\newblock A simplification of {G}irard's paradox.
\newblock In \emph{Typed Lambda Calculi and Applications (TLCA '95)}, Lecture
  Notes in Computer Science, pages 266--278. Springer, 1995.
\newblock \doi{10.1007/BFb0014058}.

\bibitem[James et~al.(2013)James, Witten, Hastie, and
  Tibshirani]{james2013islr}
Gareth James, Daniela Witten, Trevor Hastie, and Robert Tibshirani.
\newblock \emph{An Introduction to Statistical Learning}.
\newblock Springer, 2013.

\bibitem[Jun et~al.(2019)Jun, Daum, Roesch, Chasins, Berger, Just, and
  Reinecke]{jun2019tea}
Eunice Jun, Maureen Daum, Jared Roesch, Sarah Chasins, Emery Berger, Ren{\'e}
  Just, and Katharina Reinecke.
\newblock Tea: A high-level language and runtime system for automating
  statistical analysis.
\newblock In \emph{Proceedings of the 32nd Annual ACM Symposium on User
  Interface Software and Technology (UIST '19)}, pages 591--603. ACM, 2019.
\newblock \doi{10.1145/3332165.3347940}.

\bibitem[Jun et~al.(2022)Jun, Seo, Heer, and Just]{jun2022tisane}
Eunice Jun, Audrey Seo, Jeffrey Heer, and Ren{\'e} Just.
\newblock Tisane: Authoring statistical models via formal reasoning from
  conceptual and data relationships.
\newblock In \emph{Proceedings of the 2022 CHI Conference on Human Factors in
  Computing Systems (CHI '22)}, pages 1--16. ACM, 2022.
\newblock \doi{10.1145/3491102.3501888}.

\bibitem[Kawamoto et~al.(2025)Kawamoto, Kobayashi, and
  Suenaga]{kawamoto2025statwhy}
Yusuke Kawamoto, Kentaro Kobayashi, and Kohei Suenaga.
\newblock {StatWhy}: Formal verification tool for statistical hypothesis
  testing programs.
\newblock In \emph{Computer Aided Verification (CAV 2025), Part II}, volume
  15932 of \emph{Lecture Notes in Computer Science}, pages 216--230. Springer,
  2025.
\newblock \doi{10.1007/978-3-031-98679-6_10}.

\bibitem[Kohlenbach(2008)]{kohlenbach2008applied}
Ulrich Kohlenbach.
\newblock \emph{Applied Proof Theory: Proof Interpretations and their Use in
  Mathematics}.
\newblock Springer Monographs in Mathematics. Springer, 2008.
\newblock \doi{10.1007/978-3-540-77533-1}.

\bibitem[Kuchibhotla et~al.(2018)Kuchibhotla, Brown, and
  Buja]{kuchibhotla2018modelfree}
Arun~K. Kuchibhotla, Lawrence~D. Brown, and Andreas Buja.
\newblock Model-free study of ordinary least squares linear regression.
\newblock \emph{arXiv preprint arXiv:1809.10538}, 2018.

\bibitem[Kuchibhotla et~al.(2019)Kuchibhotla, Brown, Buja, and
  Cai]{kuchibhotla2019allofLR}
Arun~K. Kuchibhotla, Lawrence~D. Brown, Andreas Buja, and Junhui Cai.
\newblock All of linear regression.
\newblock \emph{arXiv preprint arXiv:1910.06386}, 2019.

\bibitem[Kuchibhotla et~al.(2021)Kuchibhotla, Rinaldo, and
  Wasserman]{kuchibhotla2021berry}
Arun~Kumar Kuchibhotla, Alessandro Rinaldo, and Larry Wasserman.
\newblock Berry--{Esseen} bounds for projection parameters and partial
  correlations with increasing dimension.
\newblock \emph{arXiv preprint arXiv:2007.09751}, 2021.

\bibitem[Lin et~al.(2025)Lin, Tang, Lyu, et~al.]{lin2025goedelproverv2}
Yong Lin, Shange Tang, Bohan Lyu, et~al.
\newblock {Goedel-Prover-V2}: Scaling formal theorem proving with scaffolded
  data synthesis and self-correction, 2025.

\bibitem[Lindley(1957)]{lindley1957paradox}
D.~V. Lindley.
\newblock A statistical paradox.
\newblock \emph{Biometrika}, 44\penalty0 (1--2):\penalty0 187--192, 1957.

\bibitem[Lindon et~al.(2026)Lindon, Ham, Tingley, and
  Bojinov]{lindon2026anytime}
Michael Lindon, Dae~Woong Ham, Martin Tingley, and Iavor Bojinov.
\newblock Anytime-valid inference in linear models with applications to
  regression-adjusted causal inference.
\newblock \emph{Journal of the American Statistical Association}, 2026.
\newblock \doi{10.1080/01621459.2026.2692052}.
\newblock arXiv:2210.08589.

\bibitem[Liu and Singh(1995)]{liusingh1995}
Regina~Y. Liu and Kesar Singh.
\newblock Using i.i.d.\ bootstrap inference for general non-i.i.d.\ models.
\newblock \emph{Journal of Statistical Planning and Inference}, 43\penalty0
  (1--2):\penalty0 67--75, 1995.

\bibitem[Lu et~al.(2024)Lu, Lu, Lange, Foerster, Clune, and
  Ha]{lu2024aiscientist}
Chris Lu, Cong Lu, Robert~Tjarko Lange, Jakob Foerster, Jeff Clune, and David
  Ha.
\newblock The {AI} scientist: Towards fully automated open-ended scientific
  discovery, 2024.
\newblock arXiv preprint.

\bibitem[Ly et~al.(2026)Ly, Turner, and Wang]{ly2026safestats}
Alexander Ly, Rosanne Turner, and Yongqi Wang.
\newblock \emph{safestats: Safe Anytime-Valid Inference}, 2026.
\newblock URL \url{https://CRAN.R-project.org/package=safestats}.
\newblock R package version 0.8.8.

\bibitem[MacKinnon and White(1985)]{mackinnon1985}
James~G. MacKinnon and Halbert White.
\newblock Some heteroskedasticity-consistent covariance matrix estimators with
  improved finite sample properties.
\newblock \emph{Journal of Econometrics}, 29\penalty0 (3):\penalty0 305--325,
  1985.

\bibitem[Marion et~al.(2026)Marion, Zhu, and Degenne]{mathlib_clt}
Etienne Marion, Thomas Zhu, and R{\'e}my Degenne.
\newblock feat: central limit theorem.
\newblock \url{https://github.com/leanprover-community/mathlib4/pull/36208},
  2026.
\newblock Merged into Mathlib, March 2026.

\bibitem[Martin-L{\"o}f(1982)]{martinlof1982constructive}
Per Martin-L{\"o}f.
\newblock Constructive mathematics and computer programming.
\newblock In \emph{Logic, Methodology and Philosophy of Science VI}, volume 104
  of \emph{Studies in Logic and the Foundations of Mathematics}, pages
  153--175. North-Holland, 1982.
\newblock \doi{10.1016/S0049-237X(09)70189-2}.

\bibitem[{Medical Research Council}(1948)]{mrc1948}
{Medical Research Council}.
\newblock Streptomycin treatment of pulmonary tuberculosis.
\newblock \emph{British Medical Journal}, 2:\penalty0 769--782, 1948.

\bibitem[{MEXT}(2026)]{mext2026aiforscience}
{MEXT}.
\newblock Basic strategic policy for promoting {AI} for {Science}.
\newblock
  \url{https://www.mext.go.jp/b_menu/shingi/chousa/shinkou/077/aifors_strategy.html},
  2026.
\newblock Formulated 31 March 2026; 2026--2030 designated an intensive reform
  period.

\bibitem[Miao et~al.(2026)Miao, Mu, Chen, and Zou]{miao2026fisher}
Jiacheng Miao, Jin Mu, Guanhua Chen, and James Zou.
\newblock Fisher-{R1}: Training {LLM} agents for reliable hypothesis testing,
  2026.
\newblock arXiv preprint, August 2026.

\bibitem[Mincer(1974)]{mincer1974}
Jacob Mincer.
\newblock \emph{Schooling, Experience, and Earnings}.
\newblock National Bureau of Economic Research, 1974.

\bibitem[{Ministry of Science and Technology of
  China}(2023)]{most2023aiforscience}
{Ministry of Science and Technology of China}.
\newblock {China} launches project to promote use of {AI} in sci-tech research.
\newblock Xinhua, via
  \url{https://english.www.gov.cn/statecouncil/ministries/202303/28/content_WS642224f1c6d0f528699dc4bd.html},
  2023.
\newblock Deployment of ``AI for Science'' announced 28 March 2023.

\bibitem[{MIT Technology Review}(2026)]{techreview2026openaiscience}
{MIT Technology Review}.
\newblock Inside {OpenAI}'s big play for science.
\newblock
  \url{https://www.technologyreview.com/2026/01/26/1131728/inside-openais-big-play-for-science/},
  2026.
\newblock 26 January 2026.

\bibitem[Necula(1997)]{necula1997pcc}
George~C. Necula.
\newblock Proof-carrying code.
\newblock In \emph{Proceedings of the 24th ACM SIGPLAN-SIGACT Symposium on
  Principles of Programming Languages (POPL '97)}, pages 106--119. ACM, 1997.
\newblock \doi{10.1145/263699.263712}.

\bibitem[Neyman(1990)]{neyman1923}
Jerzy Neyman.
\newblock On the application of probability theory to agricultural experiments.
\newblock \emph{Statistical Science}, 5\penalty0 (4):\penalty0 465--472, 1990.
\newblock Translated and edited by D. M. Dabrowska and T. P. Speed from the
  1923 Polish original.

\bibitem[Nosek et~al.(2018)Nosek, Ebersole, DeHaven, and
  Mellor]{nosek2018preregistration}
Brian~A. Nosek, Charles~R. Ebersole, Alexander~C. DeHaven, and David~T. Mellor.
\newblock The preregistration revolution.
\newblock \emph{Proceedings of the National Academy of Sciences}, 115\penalty0
  (11):\penalty0 2600--2606, 2018.
\newblock \doi{10.1073/pnas.1708274114}.

\bibitem[Nuijten et~al.(2016)Nuijten, Hartgerink, van Assen, Epskamp, and
  Wicherts]{nuijten2016prevalence}
Mich{\`e}le~B. Nuijten, Chris H.~J. Hartgerink, Marcel A. L.~M. van Assen,
  Sacha Epskamp, and Jelte~M. Wicherts.
\newblock The prevalence of statistical reporting errors in psychology
  (1985--2013).
\newblock \emph{Behavior Research Methods}, 48\penalty0 (4):\penalty0
  1205--1226, 2016.
\newblock \doi{10.3758/s13428-015-0664-2}.

\bibitem[{Open Science Collaboration}(2015)]{osc2015reproducibility}
{Open Science Collaboration}.
\newblock Estimating the reproducibility of psychological science.
\newblock \emph{Science}, 349\penalty0 (6251):\penalty0 aac4716, 2015.
\newblock \doi{10.1126/science.aac4716}.

\bibitem[{OpenAI}(2026)]{openai2026navierstokes}
{OpenAI}.
\newblock On the {Navier--Stokes} {Millennium} {Prize} problem.
\newblock \url{https://openai.com/index/navier-stokes-solution/}, 2026.
\newblock 8 September 2026.

\bibitem[{Our World in Data}(2026)]{owidmoore}
{Our World in Data}.
\newblock Transistors per microprocessor.
\newblock \url{https://ourworldindata.org/moores-law}, 2026.
\newblock Accessed September 2026.

\bibitem[Pinelis(2006)]{pinelis2006binomial}
Iosif Pinelis.
\newblock Binomial upper bounds on generalized moments and tail probabilities
  of (super)martingales with differences bounded from above.
\newblock In \emph{High Dimensional Probability}, volume~51 of \emph{IMS
  Lecture Notes--Monograph Series}, pages 33--52. Institute of Mathematical
  Statistics, 2006.
\newblock \doi{10.1214/074921706000000743}.
\newblock arXiv:math/0512301.

\bibitem[Podkopaev and Ramdas(2023)]{podkopaev2023sequential}
Aleksandr Podkopaev and Aaditya Ramdas.
\newblock Sequential predictive two-sample and independence testing.
\newblock In \emph{Advances in Neural Information Processing Systems 36
  (NeurIPS 2023)}, pages 53275--53307, 2023.
\newblock \doi{10.52202/075280-2319}.

\bibitem[Qu et~al.(2026)Qu, Chen, and Wang]{qu2026propose}
Bo~Qu, Mingguang Chen, and Licheng Wang.
\newblock Propose, don't judge: An anytime-valid referee for {LLM} agents that
  mine investment factors.
\newblock \emph{arXiv preprint arXiv:2609.27051}, 2026.

\bibitem[Ramdas and Wang(2025)]{ramdas2025hypothesis}
Aaditya Ramdas and Ruodu Wang.
\newblock Hypothesis testing with e-values.
\newblock \emph{Foundations and Trends in Statistics}, 1\penalty0
  (1--2):\penalty0 1--390, 2025.
\newblock \doi{10.1561/3600000002}.

\bibitem[Ramdas et~al.(2023)Ramdas, Gr{\"u}nwald, Vovk, and
  Shafer]{ramdas2023gametheoretic}
Aaditya Ramdas, Peter Gr{\"u}nwald, Vladimir Vovk, and Glenn Shafer.
\newblock Game-theoretic statistics and safe anytime-valid inference.
\newblock \emph{Statistical Science}, 38\penalty0 (4):\penalty0 576--601, 2023.
\newblock \doi{10.1214/23-STS894}.

\bibitem[Ren et~al.(2025)Ren, Shao, Song, Xin, et~al.]{ren2025deepseekproverv2}
Z.~Z. Ren, Zhihong Shao, Junxiao Song, Huajian Xin, et~al.
\newblock {DeepSeek-Prover-V2}: Advancing formal mathematical reasoning via
  reinforcement learning for subgoal decomposition, 2025.

\bibitem[Riess et~al.(2022)]{riess2022}
Adam~G. Riess et~al.
\newblock A comprehensive measurement of the local value of the {Hubble}
  constant.
\newblock \emph{The Astrophysical Journal Letters}, 934:\penalty0 L7, 2022.

\bibitem[Russell(1908)]{russell1908types}
Bertrand Russell.
\newblock Mathematical logic as based on the theory of types.
\newblock \emph{American Journal of Mathematics}, 30\penalty0 (3):\penalty0
  222--262, 1908.
\newblock \doi{10.2307/2369948}.

\bibitem[Sadhuka et~al.(2025)Sadhuka, Prinster, Fannjiang, Scalia, Berger,
  Regev, and Wang]{sadhuka2025evaluator}
Shuvom Sadhuka, Drew Prinster, Clara Fannjiang, Gabriele Scalia, Bonnie Berger,
  Aviv Regev, and Hanchen Wang.
\newblock E-valuator: Reliable agent verifiers with sequential hypothesis
  testing, 2025.
\newblock arXiv preprint, v2, May 2026.

\bibitem[Sargsyan(2025)]{sargsyan2025structural}
Karen Sargsyan.
\newblock Structural enforcement of statistical rigor in {AI}-driven discovery:
  A functional architecture, 2025.
\newblock arXiv preprint, v3, July 2026.

\bibitem[Schulz et~al.(2010)Schulz, Altman, Moher, and {for the CONSORT
  Group}]{schulz2010consort}
Kenneth~F. Schulz, Douglas~G. Altman, David Moher, and {for the CONSORT Group}.
\newblock {CONSORT} 2010 statement: updated guidelines for reporting parallel
  group randomised trials.
\newblock \emph{BMJ}, 340:\penalty0 c332, 2010.
\newblock \doi{10.1136/bmj.c332}.

\bibitem[Shafer(2021)]{shafer2021testing}
Glenn Shafer.
\newblock Testing by betting: A strategy for statistical and scientific
  communication.
\newblock \emph{Journal of the Royal Statistical Society Series A: Statistics
  in Society}, 184\penalty0 (2):\penalty0 407--431, 2021.
\newblock \doi{10.1111/rssa.12647}.

\bibitem[Shafer et~al.(2011)Shafer, Shen, Vereshchagin, and
  Vovk]{shafer2011test}
Glenn Shafer, Alexander Shen, Nikolai Vereshchagin, and Vladimir Vovk.
\newblock Test martingales, {Bayes} factors and $p$-values.
\newblock \emph{Statistical Science}, 26\penalty0 (1):\penalty0 84--101, 2011.
\newblock \doi{10.1214/10-STS347}.

\bibitem[Shekhar and Ramdas(2024)]{shekhar2024nonparametric}
Shubhanshu Shekhar and Aaditya Ramdas.
\newblock Nonparametric two-sample testing by betting.
\newblock \emph{IEEE Transactions on Information Theory}, 70\penalty0
  (2):\penalty0 1178--1203, 2024.
\newblock \doi{10.1109/TIT.2023.3305867}.

\bibitem[Shevtsova(2014)]{shevtsova2014doklady}
Irina~G. Shevtsova.
\newblock On the absolute constants in the {Berry}--{Esseen}-type inequalities.
\newblock \emph{Doklady Mathematics}, 89\penalty0 (3):\penalty0 378--381, 2014.
\newblock \doi{10.1134/S1064562414030338}.

\bibitem[Shevtsova(2017)]{shevtsova2017nagaev}
Irina~G. Shevtsova.
\newblock On the absolute constants in {Nagaev}--{Bikelis}-type inequalities.
\newblock In Iosif Pinelis, editor, \emph{Inequalities and Extremal Problems in
  Probability and Statistics}, pages 47--102. Elsevier, London, 2017.
\newblock \doi{10.1016/B978-0-12-809818-9.00003-3}.

\bibitem[Simpson(1951)]{simpson1951interaction}
E.~H. Simpson.
\newblock The interpretation of interaction in contingency tables.
\newblock \emph{Journal of the Royal Statistical Society Series B}, 13\penalty0
  (2):\penalty0 238--241, 1951.
\newblock \doi{10.1111/j.2517-6161.1951.tb00088.x}.

\bibitem[Sonoda et~al.(2026)Sonoda, Kasaura, Mizuno, Tsukamoto, and
  Onda]{sonoda2026rademacher}
Sho Sonoda, Kazumi Kasaura, Yuma Mizuno, Kei Tsukamoto, and Naoto Onda.
\newblock {Lean} formalization of generalization error bound by {Rademacher}
  complexity and {Dudley}'s entropy integral.
\newblock In \emph{17th International Conference on Interactive Theorem Proving
  (ITP 2026)}, volume 382 of \emph{Leibniz International Proceedings in
  Informatics (LIPIcs)}, pages 8:1--8:17. Schloss Dagstuhl -- Leibniz-Zentrum
  f{\"u}r Informatik, 2026.
\newblock \doi{10.4230/LIPIcs.ITP.2026.8}.

\bibitem[{Statlib}(2026)]{Statlib2026}
{Statlib}.
\newblock Statlib: {Lean} formalization project for probability and statistics.
\newblock \url{https://github.com/stat-lib/statlib}, 2026.

\bibitem[{StatsMLlib}(2026)]{StatsMLlib2026}
{StatsMLlib}.
\newblock {StatsMLlib}: a {Lean} 4 library for probability, statistics and
  learning theory.
\newblock \url{https://github.com/Lean-MoDS/StatsMLlib}, 2026.
\newblock Announced 7 August 2026 on the Lean community forum; website
  \url{https://statsmllib.github.io/}.

\bibitem[Tanaka and Kawamoto(2026)]{tanaka2026why3py}
Akira Tanaka and Yusuke Kawamoto.
\newblock {Why3-py}: A tool for formal verification of hypothesis testing and
  meta-analysis in {Python}, 2026.
\newblock arXiv preprint, July 2026.

\bibitem[Tao(2007)]{tao2007softhard}
Terence Tao.
\newblock Soft analysis, hard analysis, and the finite convergence principle.
\newblock Blog post, 23 May 2007,
  \url{https://terrytao.wordpress.com/2007/05/23/soft-analysis-hard-analysis-and-the-finite-convergence-principle/},
  2007.
\newblock Reprinted in \emph{Structure and Randomness}, American Mathematical
  Society, 2008.

\bibitem[Tassarotti et~al.(2021)Tassarotti, Vajjha, Banerjee, and
  Tristan]{tassarotti2021pac}
Joseph Tassarotti, Koundinya Vajjha, Anindya Banerjee, and Jean-Baptiste
  Tristan.
\newblock A formal proof of {PAC} learnability for decision stumps.
\newblock In \emph{Proceedings of the 10th ACM SIGPLAN International Conference
  on Certified Programs and Proofs (CPP 2021)}, pages 5--17. ACM, 2021.
\newblock \doi{10.1145/3437992.3439917}.

\bibitem[{TechCrunch}(2025)]{techcrunch2025msdiscovery}
{TechCrunch}.
\newblock Microsoft wants to tap {AI} to accelerate scientific discovery.
\newblock
  \url{https://techcrunch.com/2025/05/19/microsoft-wants-to-tap-ai-to-accelerate-scientific-discovery/},
  2025.
\newblock 19 May 2025.

\bibitem[{The mathlib Community}(2020)]{mathlib2020}
{The mathlib Community}.
\newblock The {Lean} mathematical library.
\newblock In \emph{Proceedings of the 9th ACM SIGPLAN International Conference
  on Certified Programs and Proofs (CPP 2020)}, pages 367--381. ACM, 2020.
\newblock \doi{10.1145/3372885.3373824}.

\bibitem[{The Royal Society}(2024)]{royalsociety2024ai}
{The Royal Society}.
\newblock Science in the age of {AI}: How artificial intelligence is changing
  the nature and method of scientific research.
\newblock Technical report, The Royal Society, London, 2024.
\newblock URL
  \url{https://royalsociety.org/news-resources/projects/science-in-the-age-of-ai/}.
\newblock May 2024.

\bibitem[{The White House}(2025)]{genesis2025eo}
{The White House}.
\newblock Launching the {G}enesis {M}ission.
\newblock Executive Order 14363,
  \url{https://www.whitehouse.gov/presidential-actions/2025/11/launching-the-genesis-mission/},
  2025.
\newblock 24 November 2025.

\bibitem[Vansteelandt and Dukes(2022)]{vansteelandt2022assumptionlean}
Stijn Vansteelandt and Oliver Dukes.
\newblock Assumption-lean inference for generalised linear model parameters.
\newblock \emph{Journal of the Royal Statistical Society Series B: Statistical
  Methodology}, 84\penalty0 (3):\penalty0 657--685, 2022.

\bibitem[Vovk and Wang(2021)]{vovk_wang2021evalues}
Vladimir Vovk and Ruodu Wang.
\newblock E-values: Calibration, combination and applications.
\newblock \emph{The Annals of Statistics}, 49\penalty0 (3):\penalty0
  1736--1754, 2021.
\newblock \doi{10.1214/20-AOS2020}.

\bibitem[Wang et~al.(2025)Wang, Unsal, Lin, et~al.]{wang2025kimina}
Haiming Wang, Mert Unsal, Xiaohan Lin, et~al.
\newblock {Kimina-Prover Preview}: Towards large formal reasoning models with
  reinforcement learning, 2025.

\bibitem[Wei et~al.(2026)Wei, Zheng, Fang, and Lu]{wei2026asymptotic}
Tingzhou Wei, Zeyu Zheng, Ethan~X. Fang, and Junwei Lu.
\newblock Hypothesis-disciplined multi-agent automated formalization of
  asymptotic statistical theory, 2026.
\newblock arXiv preprint, June 2026.

\bibitem[Welch(1947)]{welch1947}
B.~L. Welch.
\newblock The generalization of {Student's} problem when several different
  population variances are involved.
\newblock \emph{Biometrika}, 34\penalty0 (1--2):\penalty0 28--35, 1947.

\bibitem[White(1980)]{white1980}
Halbert White.
\newblock A heteroskedasticity-consistent covariance matrix estimator and a
  direct test for heteroskedasticity.
\newblock \emph{Econometrica}, 48\penalty0 (4):\penalty0 817--838, 1980.

\bibitem[Wood(2017)]{wood2017gam}
Simon~N. Wood.
\newblock \emph{Generalized Additive Models: An Introduction with {R}}.
\newblock Chapman and Hall/CRC, 2nd edition, 2017.

\bibitem[Wooldridge(2019)]{wooldridge_ie}
Jeffrey~M. Wooldridge.
\newblock \emph{Introductory Econometrics: A Modern Approach}.
\newblock Cengage, 2019.

\bibitem[Yan(2026)]{yan2026probabilityapproximation}
Asher Yan.
\newblock {ProbabilityApproximation}: {Berry}--{Esseen} bounds for independent
  sums.
\newblock Lean 4 library, version 0.9.6, released 20 July 2026, 2026.
\newblock URL \url{https://github.com/Polarnova/ProbabilityApproximation}.
\newblock Apache-2.0 licence.

\bibitem[Zhang et~al.(2026)Zhang, Lee, and Liu]{zhang2026ai4slt}
Yuanhe Zhang, Jason~D. Lee, and Fanghui Liu.
\newblock {AI4SLT}: Empirical processes in {Lean} 4 for formal statistical
  learning theory.
\newblock In \emph{Proceedings of the 43rd International Conference on Machine
  Learning (ICML 2026)}, 2026.
\newblock PMLR volume and pages not yet available.

\end{thebibliography}

\appendix
\section{The betting analogy}
\label{app:betting}
The world of betting gives a useful interpretation of the e-value \citep{shafer2011test,shafer2021testing,ramdas2023gametheoretic,grunwald2024safe}: a bookmaker is imagined to believe the null model for the data; a bet with a stake of 1 unit offers a payout $e(y)$
depending on the realised value of the data $y$; this bet is acceptable to the bookmaker if (in their eyes) its expectation does not exceed 1. A large payout is evidence against $H_0$ in the plain sense that losing a great deal of money points to a flaw in the bookmaker's model.

The size of the assumption class can be interpreted as the bookmaker's advantage: The larger the class, the weaker the assumptions, the less any bet can pay. The Bahadur--Savage theorem \citep{bahadur_savage1956} (Section~\ref{sec:paradoxes}) shows a case in which the assumption class is so large than no bet can have positive expected return even when the null hypothesis is false.

The betting picture also makes it intuitive how evidence can accumulate over time and across studies without hitting the difficulties that p-values meet under multiple comparisons and optional stopping. E-values of arbitrary dependence may be combined by averaging, just as a bookmaker expects to win, on average, against multiple punters. It is perfectly valid to report the present e-value, or choose ask for more data and continue, just as a bookmaker expects to win whether the punter stops or decides to continue betting based on past outcomes. Obviously we do not view these analogies as formal guarantees, but they evoke the possibility of extending the protocol to a full ``betting market'' involving multiple agents, staged release of data, and continuation of studies.

\section{Description of proofs}
\label{app:methods}
With $\varepsilon_i = y_i-\mu_i$ denoting the true errors, we have
\begin{equation}
T_{\mathtt{raw}} = a^\top(\hat\beta-\beta^\star) = \sum \gamma_i \varepsilon_i, \label{eq:weighted_sum}
\end{equation}
where the weights $\gamma_i = a^\top(\+X^\top\+X)^{-1}x_i$, with $x_i$ the $i$th row of $\+X$, are known (the subscript $\mathtt{raw}$ standing for unnormalised).

The RHS is a weighted sum of independent zero mean random variables, and is completely unaffected by any model misspecification.

The following bounds are now used; for $\lambda \geq 0$
\begin{align}
\E\big(e^{\lambda\gamma_i\varepsilon_i}\big) &\;\le\; \exp\!\big(\lambda^2\gamma_i^2B_i^2/2\big) && \text{if $\varepsilon_i\in[-B_i,B_i]$} \label{eq:mgf_hoeffding}\\
\E\big(e^{\lambda\gamma_i\varepsilon_i}\big) &\;\le\; \exp\!\Big(\tfrac{\lambda^2\gamma_i^2s_i^2}{2(1-\lambda M/3)}\Big) && \text{if $\varepsilon_i\in[-B_i,B_i]$, $\mathrm{sd}(\varepsilon_i)\le s_i$; $0\le\lambda<3/M$} \label{eq:mgf_bernstein}\\
\E\big(e^{\lambda\gamma_i\varepsilon_i}\big) &\;\le\; p_ie^{\lambda b_i}+(1-p_i)e^{-\lambda c_i} && \text{if $\varepsilon_i\in[-B_i,B_i]$, $\mathrm{sd}(\varepsilon_i)\le s_i$} \label{eq:mgf_twopoint}
\end{align}
where $M=\max_i|\gamma_i|B_i$, $b_i=|\gamma_i|B_i$, $c_i=|\gamma_i|s_i^2/B_i$ and $p_i=s_i^2/(B_i^2+s_i^2)$. The first is Hoeffding's lemma \citep{hoeffding1963}; the second is Bennett's lemma \citep{bennett1962}; the third is the two-point moment generating function bound, see e.g. \citet[Lemma 3.2]{pinelis2006binomial}.

Whichever line above we use, denoting the RHS by $u_i$, the variable $E_{\lambda} \coloneqq e^{\lambda T_{\mathtt{raw}}}/\prod_i u_i$ is a valid e-value since:
\[
\E\bigg(\frac{e^{\lambda T_{\mathtt{raw}}}}{\prod_i u_i}\bigg) \;=\; \prod_i \frac{\E\big(e^{\lambda\gamma_i\varepsilon_i}\big)}{u_i} \;\le\; 1,
\]
using independence of the errors. Corresponding p-values are obtained through Markov's inequality (for nonnegative $X$ and $t>0$, $\Prob(X \ge t)\le \E(X)/t$): for $\lambda>0$,
\[
\Prob(T_{\mathtt{raw}}\ge t)\;=\;\Prob\big(e^{\lambda T_{\mathtt{raw}}}\ge e^{\lambda t}\big)\;\le\;e^{-\lambda t}\,\E\big(e^{\lambda T_{\mathtt{raw}}}\big)\;\le\;e^{-\lambda t}\prod_i u_i.
\]
Since the bound holds for any $\lambda > 0$, the value $\lambda$ can be chosen to make the bound small, after observing the data. This produces the standard Hoeffding and Bernstein bounds, and for the two-point case we optimise the bound numerically (which is also valid).

Observe that optimising $\lambda$ after observing the data is \emph{not valid} in the case of an e-value. Instead, we report the (valid) average of $E_{\lambda_1}, E_{-\lambda_1}, \ldots, E_{\lambda_k},E_{-\lambda_k}$ (in +/- pairs because we are conducting a two-sided test) over a fixed-in-advance grid $\lambda_1, \ldots, \lambda_k$.

With $\hat\varepsilon_i = y_i - x_i^\top\hat\beta$ denoting the residuals, let
\[
T_{\mathtt{norm}} \;=\; \frac{T_{\mathtt{raw}}}{D}, \qquad D^2 \;=\; \sum_i \gamma_i^2\, d_i\, \hat\varepsilon_i^2.
\]
$D$ is a heteroscedasticity-consistent (HC) standard error \citep{white1980,mackinnon1985}, with 4 variants
\[
d_i^{\mathrm{HC0}} = 1, \qquad
d_i^{\mathrm{HC1}} = \frac{n}{\,n-p\,}, \qquad
d_i^{\mathrm{HC2}} = \frac{1}{\,1-h_i\,}, \qquad
d_i^{\mathrm{HC3}} = \frac{1}{\,(1-h_i)^2\,},
\]
where $h_i = x_i^\top(\+X^\top\+X)^{-1}x_i$ are the leverages.

Under regularity conditions $T_{\mathtt{raw}}/\mathrm{sd}(T_{\mathtt{raw}}) \rightsquigarrow \text{normal}(0,1)$ and $D^2/\sum_i\gamma_i^2(\sigma_i^2+r_i^2) \overset{p}{\rightarrow} 1$, where $\sum_i\gamma_i^2(\sigma_i^2+r_i^2)\ge\Var(T_{\mathtt{raw}})$ (convergence in distribution and in probability, respectively).

The resulting theoretical picture might come as a `pleasant surprise': the reported uncertainty is conservative, over-estimating the variability, catering for a \emph{worst-case} scenario in which model is \emph{correct}. This asymptotic over-estimation of the variance under misspecification is known in several places \citep{fahrmeir1990, liusingh1995, abadie2014fixed, kuchibhotla2019allofLR, neyman1923, abadie2020sampling}, the analysis by \citep[Section 3]{kuchibhotla2018modelfree} being the closest to what we have formalised. To our knowledge, the full treatment of HC0--HC3 under misspecification and deterministic design is not in the literature.

Consequently, the p-value $2\{1-\Phi(|T_{\mathtt{norm}}|)\}$, where $\Phi$ is the normal distribution function, is asymptotically conservative:
\[
\limsup_{n\to\infty}\ \Prob\big(2\{1-\Phi(|T_{\mathtt{norm}}|)\}\le\alpha\big)\;\le\;\alpha \quad\text{for every }\alpha,
\]
A finite-sample version of this p-value is obtained through the following inclusion, holding for any $\theta\in(0,1)$, with $\nu\coloneqq\mathrm{sd}(T_{\mathtt{raw}})$, $\nu^2=\sum_i\gamma_i^2\sigma_i^2$, $\sigma_i^2=\Var(\varepsilon_i)$:
\[
\big\{|T_{\mathtt{norm}}|\ge t\big\}\;\subseteq\;\big\{|T_{\mathtt{raw}}|\ge t\sqrt\theta\,\nu\big\}\;\cup\;\big\{D^2\le\theta\nu^2\big\}
\]
(on the event $|T_{\mathtt{norm}}|\ge t$, either a) $D^2>\theta\nu^2$, implying $|T_{\mathtt{raw}}|=|T_{\mathtt{norm}}|\,D\ge t\sqrt\theta\,\nu$, or b) $D^2\le\theta\nu^2$), so that
\[
\Prob\big(|T_{\mathtt{norm}}|\ge t\big)\;\le\;\Prob\big(|T_{\mathtt{raw}}|\ge t\sqrt\theta\,\nu\big)\;+\;\Prob\big(D^2\le\theta\nu^2\big).
\]
The value $\theta$ is chosen at the end.

The first probability is bounded by the Berry--Esseen theorem for independent, non-identical summands, in its combined uniform and nonuniform form: for every $z$,
\[
\Big|\Prob\Big(\tfrac{T_{\mathtt{raw}}}{\nu}\le z\Big)-\Phi(z)\Big|\ \le\ \varrho\,\min\Big\{0.5583,\ \frac{21.82}{(1+|z|)^3}\Big\},\qquad \varrho=\frac{\sum_i|\gamma_i|^3\,\E|\varepsilon_i|^3}{\nu^{3}},
\]
the two constants being literature values, not machine-checked \citep{shevtsova2014doklady,shevtsova2017nagaev}. The ratio $\varrho$ is not computable, because the moments of the errors are unknown, but assuming $\E|\varepsilon_i|^3\le b_3\sigma_i^3$ and $\sigma_i\in[s_{\min},s_{\max}]$, the numerator is at most $b_3s_{\max}^3\sum_i|\gamma_i|^3$ and $\nu^3\ge s_{\min}^3(\sum_i\gamma_i^2)^{3/2}$, so
\[
\varrho\ \le\ \bar\varrho\ \coloneqq\ b_3\Big(\frac{s_{\max}}{s_{\min}}\Big)^{3}\frac{\sum_i|\gamma_i|^3}{\big(\sum_i\gamma_i^2\big)^{3/2}},
\]
and hence
\[
\Prob\big(|T_{\mathtt{raw}}|\ge t\sqrt\theta\,\nu\big)\ \le\ 2\big\{1-\Phi(t\sqrt\theta)\big\}\ +\ 2\,\bar\varrho\,\min\Big\{0.5583,\ \frac{21.82}{(1+t\sqrt\theta)^3}\Big\}.
\]

The second probability is bounded by Cantelli's inequality, the one-sided form of Chebyshev's: for a random variable $X$ with finite variance and any $a>0$,
\[
\Prob\big(X-\E X\le -a\big)\ \le\ \frac{\Var(X)}{\Var(X)+a^2}.
\]
Applied to $X=D^2$ with $a=\Delta\coloneqq\E D^2-\theta\nu^2$, the \emph{margin} of the mean of $D^2$ over the threshold, this gives, whenever $\Delta>0$ (a condition on $\theta$),
\begin{equation}
\Prob\big(D^2\le\theta\nu^2\big)\ \le\ \frac{\Var(D^2)}{\Var(D^2)+\Delta^2}. \label{eq:cantelli_D}
\end{equation}
Write $\hat\varepsilon=r+\tilde\varepsilon$, where $r=\mu-\+X\beta^\star$ is the model error and $\tilde\varepsilon=(\+I-\+H)\varepsilon$, and $w_i=\gamma_i^2d_i$. Then
\[
D^2\ =\ \sum_iw_i(r_i+\tilde\varepsilon_i)^2\ =\ \sum_iw_ir_i^2\ +\ 2\sum_iw_ir_i\tilde\varepsilon_i\ +\ \sum_iw_i\tilde\varepsilon_i^2 .
\]
The middle term has mean zero, so the margin $\Delta=\E D^2-\theta\nu^2$ grows with misspecification, through $\rho^2\coloneqq\sum_iw_ir_i^2$ (bringing the bound \eqref{eq:cantelli_D} down); but so does $\Var(D^2)$, through the same middle term (pushing it up). However, $\Delta^2$ grows like $\rho^4$ and $\Var(D^2)$ at most like $\rho^2$, so for large $\rho$ the gain in \eqref{eq:cantelli_D} through $\Delta^2$ outweighs the loss through $\Var(D^2)$, and taking the worst case over all $r$ gives a misspecification-free bound. Concretely one obtains
\[
\frac{\Var(D^2)}{\Delta^2}\ \le\ \bar q(\theta)\qquad\text{for every error distribution in the class and every }r,
\]
and since $x/(x+y)$ increases in $x$ and decreases in $y$, Cantelli's bound becomes
\[
\Prob\big(D^2\le\theta\nu^2\big)\ \le\ \frac{\Var(D^2)}{\Var(D^2)+\Delta^2}\ \le\ \frac{\bar q(\theta)}{1+\bar q(\theta)}.
\]
The expression for $\bar q(\theta)$ and its derivation are in Appendix~\ref{app:denominator}; it is valid for every $\theta$ at which the margin is positive over the declared class, which under HC3 is every $\theta\in(0,1)$, and no other condition on the leverages is imposed. The derivation was done by AI and is machine-checked for all of HC0--HC3 (\lstinline|finiteN_tail_twoSided_cantelli|).

Assembling the two parts, for every admissible $\theta$,
\[
\Prob\big(|T_{\mathtt{norm}}|\ge t\big)\ \le\ 2\big\{1-\Phi(t\sqrt\theta)\big\}\ +\ 2\,\bar\varrho\,\min\Big\{0.5583,\ \frac{21.82}{(1+t\sqrt\theta)^3}\Big\}\ +\ \frac{\bar q(\theta)}{1+\bar q(\theta)},
\]
and since the bound is valid for each such $\theta$, the reported p-value is the minimum over $\theta$.
\section{Welch t-test}
\label{app:welch}
The Welch t-test for the difference in the mean outcomes of two groups, certainly the most frequently performed statistical procedure in science, arises as a special case. The outcomes are recorded in $y$ and in this case the rows of $\+X$ are set either to $(1,0)$ or $(0,1)$, encoding group membership. The Welch statistic \citep{welch1947} is
\[\frac{\bar{y}_A - \bar{y}_B}{\sqrt{s_A^2/n_A + s_B^2/n_B}} = \frac{a^\top \hat\beta}{\sqrt{a^\top \hat{\+V}^{\mathrm{HC2}}\, a}},\]
where,
\begin{itemize}
\item on the left: $\bar{y}_g$, $s_g^2$ and $n_g$ are the sample mean, variance and size of group $g$;
\item on the right: $\hat\beta$ is the ordinary least squares estimate, $\hat{\+V}^{\mathrm{HC2}}$ is the ``HC2'' covariance estimate for $\hat\beta$ (both defined below), and $a = [1, -1]^\top$.
\end{itemize}

The identity above is proved in theorem \texttt{hc2\_studentized\_twoSample\_eq\_welch} of the file \texttt{Ols/Welch.lean}.

\section{The denominator term of the normal-approximation bound [AI]}
\label{app:denominator}
Notation as in Section~4: $w_i=\gamma_i^2d_i$, $\+W=\mathrm{diag}(w)$, $\hat\varepsilon=r+\tilde\varepsilon$ with $\tilde\varepsilon=(\+I-\+H)\varepsilon$, and
\[
D^2\ =\ \rho^2\ +\ A\ +\ B,\qquad \rho^2=\sum_iw_ir_i^2,\quad A=2\sum_iw_ir_i\tilde\varepsilon_i=2u^\top\varepsilon,\quad B=\sum_iw_i\tilde\varepsilon_i^2=\varepsilon^\top\+Q\varepsilon,
\]
with $u=(\+I-\+H)\+Wr$ and $\+Q=(\+I-\+H)\+W(\+I-\+H)$. Since $\E A=0$ and $\E B=\sum_jQ_{jj}\sigma_j^2$,
\[
\Delta\ =\ \E D^2-\theta\nu^2\ =\ \rho^2+\sum_jc_j\sigma_j^2,\qquad c_j\coloneqq Q_{jj}-\theta\gamma_j^2,
\]
and, the first term of $D^2$ being a constant, $\Var(D^2)=\Var(B)+\Var(A)+2\,\mathrm{Cov}(A,B)$. Let $g=\max_iw_i$ and $S=(\sum_iQ_{ii}^2)^{1/2}$. Under the declared constants, using independence of the errors, $\E\varepsilon_i^4-\sigma_i^4\le(\kappa-1)\sigma_i^4$, the Cauchy--Schwarz inequality, and $\|u\|\le\|\+Wr\|\le\sqrt g\,\rho$ (the first because $\+I-\+H$ is an orthogonal projection),
{\small\begin{align*}
\Var(B)&=\sum_iQ_{ii}^2(\E\varepsilon_i^4-\sigma_i^4)+2\sum_{i\ne j}Q_{ij}^2\sigma_i^2\sigma_j^2\le V_0\coloneqq s_{\max}^4\Big\{(\kappa-1)\sum_iQ_{ii}^2+2\sum_{i\ne j}Q_{ij}^2\Big\},\\
\Var(A)&=4\sum_iu_i^2\sigma_i^2\ \le\ 4s_{\max}^2g\,\rho^2,\\
|\mathrm{Cov}(A,B)|&=2\Big|\sum_iQ_{ii}u_i\,\E\varepsilon_i^3\Big|\ \le\ 2b_3s_{\max}^3S\|u\|\ \le\ 2b_3s_{\max}^3S\sqrt g\,\rho,\\
\Delta&=\rho^2+\sum_jc_j\sigma_j^2\ \ge\ \rho^2+a_-,\qquad a_-\ \coloneqq\ s_{\min}^2\sum_{j:\,c_j\ge0}c_j+s_{\max}^2\sum_{j:\,c_j<0}c_j,
\end{align*}}
the last line placing each $\sigma_j^2$ at the end of $[s_{\min}^2,s_{\max}^2]$ that minimises $c_j\sigma_j^2$, so that $a_-$ is the smallest margin over the declared class (attained at $r=0$). The Cantelli ratio $x/(x+y)$ increases in $x$ and decreases in $y$, so, for any $r$,
\[
\frac{\Var(D^2)}{\Var(D^2)+\Delta^2}\ \le\ \frac{V(\rho)}{V(\rho)+(\rho^2+a_-)^2},\qquad V(\rho)\coloneqq V_0+4s_{\max}^2g\,\rho^2+4b_3s_{\max}^3S\sqrt g\,\rho .
\]
The right-hand side is a function of $\rho$ alone; it is less than $1$ for every $\rho$ (when $a_->0$) and tends to $0$ as $\rho\to\infty$, so its supremum over $\rho\ge0$ is attained and is less than $1$: this is the misspecification-free bound. A closed form that avoids the maximisation: writing $q(\rho)=V(\rho)/(\rho^2+a_-)^2$, the bound is $q/(1+q)$, increasing in $q$, and the three terms of $q$ are separately maximised at $\rho^2=0$, $\rho^2=a_-$ and $\rho^2=a_-/3$ (using $(x+a_-)^2\ge4xa_-$ and $\sqrt x/(x+a_-)^2\le\tfrac{3\sqrt3}{16}a_-^{-3/2}$), giving
\[
q(\rho)\ \le\ \bar q(\theta)\ \coloneqq\ \frac{V_0}{a_-^2}+\frac{s_{\max}^2g}{a_-}+\frac{3\sqrt3}{4}\cdot\frac{b_3s_{\max}^3S\sqrt g}{a_-^{3/2}},\qquad
\Prob\big(D^2\le\theta\nu^2\big)\ \le\ \frac{\bar q(\theta)}{1+\bar q(\theta)},
\]
which overstates $\sup_\rho q(\rho)$ by at most a factor of three. The only condition is $a_-(\theta)>0$. Keeping only the $i=j$ term of $Q_{jj}$ gives $c_j\ge\gamma_j^2\{d_j(1-h_j)^2-\theta\}$, so under HC3 ($d_j(1-h_j)^2=1$) every $c_j\ge(1-\theta)\gamma_j^2\ge0$ and $a_-\ge(1-\theta)s_{\min}^2\sum_j\gamma_j^2>0$ for every $\theta\in(0,1)$; under HC0--HC2 some $c_j$ can be negative at high leverage and $a_-$ has to be checked. All of this is machine-checked (\lstinline|finiteN_tail_twoSided_cantelli| and the lemmas \lstinline|aMinus|, \lstinline|cantelliQBar|, \lstinline|aMinus_pos_hc3| in \texttt{Ols/FiniteN.lean}).

\section{Datasets}
\label{app:datasets}
The union of assumptions needed (see Table~\ref{tab:theorems}) across all methods is: the variance lower bound ($\sigma_i\ge s_{\min}$), a variance upper bound ($\sigma_i\le s_{\max}$, or $\mathrm{sd}(\varepsilon_i)\le s_i$ per observation), an error upper bound ($|\varepsilon_i|\le B_i$), a third moment upper bound ($\E|\varepsilon_i|^3\le b_3\sigma_i^3$), a fourth moment upper bound ($\E\varepsilon_i^4\le\kappa\sigma_i^4$), and independence throughout. We provide the values assumed for each, per dataset, below. In all cases, the normal approximation assumes $s_{\min}=s_{\max}$, $b_3=\sqrt{8/\pi}$ and $\kappa=3$.

{\tt cars} (teaching): Speed ($x$) of cars and the distances ($y$) taken to stop ($n=50$). Standard pedagogical example; testing whether slope is zero. Data from R package \texttt{datasets}. \emph{Reported p-value:} from public teaching materials (the r-statistics.co linear regression tutorial and the University of Sheffield course text MAS61004, \S4.3). \emph{Assumptions:} independent errors; $|\varepsilon_i|\le175$\,ft; $\mathrm{sd}(\varepsilon_i)\le35$\,ft.

{\tt Hubble} (science): Distances ($x$) and recession velocities ($y$) of galaxies with Cepheid-calibrated distance ($n=22$). First empirical discovery of the expansion of the universe \citep{hubble1929} (data re-measured by \citet{freedman2001hst}). Example from \citet[\S1.1.3]{wood2017gam}, testing whether the universe is $6000$ years old. Data from R package \texttt{gamair}. \emph{Reported p-value:} from \citet[\S1.1.3]{wood2017gam}. \emph{Assumptions:} independent errors; $|\varepsilon_i|\le2000$\,km/s; $\mathrm{sd}(\varepsilon_i)\le500$\,km/s.

{\tt Galton} (science): heights ($y$) of adult children and mid-parent heights ($x$) ($n=928$); the dataset by which \citet{galton1886} discovered regression to the mean; testing whether slope is zero. Data from R package \texttt{HistData}. \emph{Reported p-value:} from a public RPubs analysis of this dataset. \emph{Assumptions:} independent errors; $|\varepsilon_i|\le18$\,in; $\mathrm{sd}(\varepsilon_i)\le4.5$\,in.

{\tt Boston} (teaching): median home values ($y$) of Boston census tracts and thirteen covariates ($x$) including air pollution ($n=506$); from the willingness-to-pay-for-clean-air study of \citet{harrison1978}. Standard pedagogical example \citep[\S3.6]{james2013islr}, testing whether the pollution (NOx) coefficient is zero. Data from R package \texttt{MASS}. \emph{Reported p-value:} from \citet[p.~114]{james2013islr}. \emph{Assumptions:} independent errors; $|\varepsilon_i|\le45$ and $\mathrm{sd}(\varepsilon_i)\le10$, in thousands of 1970 dollars.

{\tt Mincer} (teaching): log hourly wages ($y$) and education, experience and tenure ($x$) ($n=526$, US CPS 1976); the return-to-education regression of labour economics \citep{mincer1974}; standard pedagogical example \citep[Example 4.1]{wooldridge_ie}, testing whether the education coefficient is zero. Data from R package \texttt{wooldridge}. \emph{Reported p-value:} from the printed statistic in \citet[Example 4.1]{wooldridge_ie}. \emph{Assumptions:} independent errors; $|\varepsilon_i|\le3.6$ and $\mathrm{sd}(\varepsilon_i)\le0.9$, on the log-wage scale.

{\tt Card--Krueger} (policy): changes in fast-food employment ($y$) and a New-Jersey-versus-Pennsylvania indicator ($x$) ($n=384$) after New Jersey's 1992 minimum-wage rise; the natural experiment of \citet{card1994}, part of the 2021 Nobel citation; testing whether the difference is zero. Data from David Card's public archive. \emph{Reported p-value:} from the printed statistic in \citet[Table 4]{card1994}. \emph{Assumptions:} independent errors; $|\varepsilon_i|\le70$ and $\mathrm{sd}(\varepsilon_i)\le18$ full-time-equivalent employees.

{\tt Reinhart--Rogoff} (policy): real GDP growth ($y$) of advanced economies and public-debt categories ($x$) ($n=1175$ country-years, 1946--2009); the corrected data behind the austerity debate; testing whether the $\ge90\%$-debt coefficient is zero. Data from the replication files of \citet{herndon2014}. \emph{Reported p-value:} from the printed statistic in \citet[Table 4]{herndon2014}. \emph{Assumptions:} independent errors; $|\varepsilon_i|\le30$ and $\mathrm{sd}(\varepsilon_i)\le6$ percentage points of annual growth.

{\tt streptomycin} (medicine): deaths within six months ($y$) and a streptomycin-versus-bed-rest indicator ($x$) ($n=107$); the first modern randomised controlled trial \citep{mrc1948}; testing whether the mortality difference is zero. Data from R package \texttt{medicaldata}. \emph{Reported p-value:} from \citet[p.~771]{mrc1948}. \emph{Assumptions:} independent errors; $|\varepsilon_i|\le1$ and $\mathrm{sd}(\varepsilon_i)\le\tfrac12$, which hold for any $0/1$ response.

{\tt anorexia} (medicine): weight changes ($y$) of anorexia patients and a family-therapy-versus-control indicator ($x$) ($n=43$) \citep{hand1993}; the textbook Welch two-sample setting; testing whether the difference is zero. Data from R package \texttt{MASS}. \emph{Reported p-value:} from none printed; computed by us. \emph{Assumptions:} independent errors; $|\varepsilon_i|\le45$\,lb; $\mathrm{sd}(\varepsilon_i)\le15$\,lb.

{\tt GISTEMP} (science): annual global mean temperature anomalies ($y$) and year ($x$) ($n=56$, 1970--2025); testing whether the warming trend is zero. Data from \citet{gistemp2026}. \emph{Reported p-value:} from none printed; computed by us. \emph{Assumptions:} independent errors; $|\varepsilon_i|\le1.0\,^\circ$C; $\mathrm{sd}(\varepsilon_i)\le0.25\,^\circ$C.

{\tt Moore} (AI): $\log_2$ transistors per microprocessor ($y$) and year ($x$) ($n=39$, 1971--2021); Moore's law; testing whether the doubling rate is zero. Data from \citet{owidmoore}. \emph{Reported p-value:} from none printed; computed by us. \emph{Assumptions:} independent errors; $|\varepsilon_i|\le6$ and $\mathrm{sd}(\varepsilon_i)\le1.5$ doublings ($\log_2$ scale).

{\tt Chinchilla} (AI): log excess losses ($y$) of language-model training runs and log model size with log training tokens ($x$) ($n=245$), reconstructed from \citet{hoffmann2022} by \citet{besiroglu2024}; the basis of compute-optimal scaling; testing whether the data exponent is zero. Data from the release of \citet{besiroglu2024}. \emph{Reported p-value:} from none printed; computed by us. \emph{Assumptions:} independent errors; $|\varepsilon_i|\le1.0$ and $\mathrm{sd}(\varepsilon_i)\le0.2$, on the log excess-loss scale.

{\tt SH0ES} (science): the \citet{riess2022} distance-calibration system for the Hubble constant ($n=3492$); testing $H_0$ against the Planck value (the ``Hubble tension''). Data from the public PantheonPlusSH0ES release. \emph{Reported p-value:} from the five-sigma statement of \citet{riess2022}. \emph{Assumptions:} independent errors; per observation, $|\varepsilon_i|\le6e_i$ and $\mathrm{sd}(\varepsilon_i)\le1.5e_i$, where $e_i$ is the quoted measurement error; the normal approximation is not applicable ($h_{\max}=0.53$).

\end{document}